%% file: main.tex
\pdfoutput=1  %

\documentclass[10pt,twocolumn,letterpaper]{article}

\usepackage[pagenumbers]{cvpr} %

\input{preamble}

\definecolor{cvprblue}{rgb}{0.21,0.49,0.74}
\usepackage[pagebackref,breaklinks,colorlinks,allcolors=cvprblue]{hyperref}

\def\confName{CVPR}
\def\confYear{2027}

\title{Triangulation-Guided and Adaptive Matching for 3DGS Surface Reconstruction}

\author{
    Lorenzo De Rebotti$^{1}$
    \qquad
    Emanuele Giacomini$^{1}$
    \qquad
    Luca Di Giammarino$^{1}$
    \\
    Martin R. Oswald$^{2}$
    \qquad
    Giorgio Grisetti$^{1}$
    \vspace{0.5em}
    \\
    $^{1}$Sapienza University of Rome, Italy
    \qquad
    $^{2}$University of St.~Gallen, Switzerland
    \\
    {\small\url{https://rvp-group.github.io/tgam-gs}}
}

\begin{document}
\twocolumn[{%
\renewcommand\twocolumn[1][]{#1}%
\maketitle
\begin{center}
  \centering
  \captionsetup{type=figure}
  \vspace{-24pt}%
  {\fontsize{8pt}{9.6pt}\selectfont\def\svgwidth{0.92\textwidth}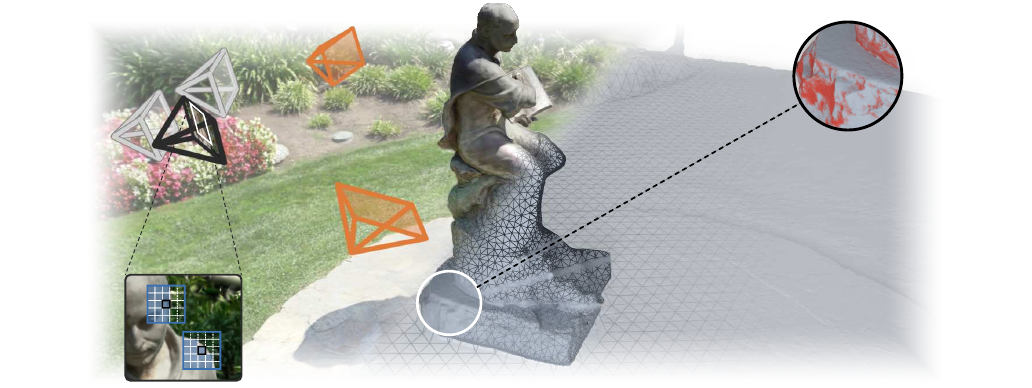}
  \captionof{figure}{Ignatius: \acs*{3dgs} rendering (left) and extracted mesh
  (right). Our multi-view loss pairs a reference camera (black) with neighbors
  that form a wide triangulation angle (\textcolor{teaserorange}{orange})
  instead of the nearest ones (gray), and its bilateral \acs*{ncc} ignores the
  pixels of a patch across an edge (\textcolor{teaserblue}{blue}). Circles:
  GGGS~\cite{zhang2026geometrygrounded}, G.~Wrapping~\cite{gomez2026blobs}, and
  ours, colored by distance to the ground-truth scan ($\tau$: F-score
  threshold).}
  \label{fig:teaser}
\end{center}%
}]
\input{sec/0_abstract}
\input{sec/1_intro}

\input{sec/2_related}
\input{sec/3_method}

\input{sec/4_experiments}

\input{sec/5_conclusion}
\paragraph{Acknowledgments}
This work was partially supported by the Italian Space Agency (ASI) under the framework of the PEGASUS Agreement/Contract No.~2025-5-I.0.
{
    \small
    \bibliographystyle{ieeenat_fullname}
    \bibliography{strings,main}
}

\appendix
\input{sec/X_suppl}

\end{document}

%% file: preamble.tex
\usepackage{acro}       %
\usepackage{colortbl}   %
\usepackage{scalerel}   %

\definecolor{bestcolor}{HTML}{C0E2CA}
\definecolor{sbestcolor}{HTML}{E2EDB9}

\definecolor{firstcolor}{HTML}{FFB3B3}
\definecolor{secondcolor}{HTML}{FFDAB3}
\definecolor{thirdcolor}{HTML}{FFFFB3}
\newcommand{\first}[1]{\cellcolor{firstcolor}\textbf{#1}}
\newcommand{\second}[1]{\cellcolor{secondcolor}\underline{#1}}
\newcommand{\third}[1]{\cellcolor{thirdcolor}#1}
\definecolor{teaserblue}{HTML}{3A6FB0}   %
\definecolor{teaserorange}{HTML}{E07B39} %
\definecolor{firstnvscolor}{HTML}{D9B3FF}
\definecolor{secondnvscolor}{HTML}{E8D1FF}
\definecolor{thirdnvscolor}{HTML}{F4E8FF}
\newcommand{\firstnvs}[1]{\cellcolor{firstnvscolor}\textbf{#1}}
\newcommand{\secondnvs}[1]{\cellcolor{secondnvscolor}\underline{#1}}
\newcommand{\thirdnvs}[1]{\cellcolor{thirdnvscolor}#1}

\newcommand{\bW}{\mathbf{W}}

\newcommand{\bt}{\mathbf{t}}

\newcommand{\bK}{\mathbf{K}}

\newcommand{\bH}{\mathbf{H}}

\DeclareMathOperator*{\argmax}{argmax}

\def\eqref#1{Eq.~(\ref{#1})}

\def\scannetpp{ScanNet++\xspace}
\def\mipnerf{Mip-NeRF 360\xspace}
\def\dtu{DTU\xspace}
\DeclareAcronym{3dgs}{
    short=3DGS,
    long= 3D Gaussian Splatting
}
\DeclareAcronym{tnt}{
    short = TnT,
    long = Tanks and Temples
}
\DeclareAcronym{mvs}{
    short = MVS,
    long = Multi-View Stereo
}
\DeclareAcronym{ncc}{
    short = NCC,
    long = Normalized Cross-Correlation
}
\DeclareAcronym{sfm}{
    short = SfM,
    long = Structure from Motion
}
\DeclareAcronym{nvs}{
    short = NVS,
    long = Novel View Synthesis
}
\DeclareAcronym{fps}{
    short = FPS,
    long = Frames Per Second
}
\DeclareAcronym{psnr}{
    short=PSNR,
    long=Peak Signal-to-Noise Ratio
}
\DeclareAcronym{ssim}{
    short=SSIM,
    long=Structural Similarity Index Measure
}
\DeclareAcronym{lpips}{
    short=LPIPS,
    long=Learned Perceptual Image Patch Similarity
}
\newcommand{\tnt}{\ac{tnt}\xspace}

\makeatletter
\@ifpackageloaded{lineno}{%
  \IfFormatAtLeastTF{2025-06-01}{%
    \RemoveFromHook{build/column/before}[lineno]%
    \AtBeginDocument{%
      \def\@LN@makecol{%
        \@LN@orig@makecol
        \setbox\@outputbox\vbox{%
          \boxmaxdepth\@maxdepth
          \protected@write\@auxout{}{%
            \string\def\string\@LN@column{\if@firstcolumn1\else2\fi}}%
          \box\@outputbox}}}%
  }{}%
}{}
\makeatother

\renewcommand{\paragraph}[1]{\par\vspace{.5em}\noindent\textbf{#1.}}

%% file: figures/teaser_single.pdf_tex
\begingroup%
  \makeatletter%
  \providecommand\color[2][]{%
    \errmessage{(Inkscape) Color is used for the text in Inkscape, but the package 'color.sty' is not loaded}%
    \renewcommand\color[2][]{}%
  }%
  \providecommand\transparent[1]{%
    \errmessage{(Inkscape) Transparency is used (non-zero) for the text in Inkscape, but the package 'transparent.sty' is not loaded}%
    \renewcommand\transparent[1]{}%
  }%
  \providecommand\rotatebox[2]{#2}%
  \newcommand*\fsize{\dimexpr\f@size pt\relax}%
  \newcommand*\lineheight[1]{\fontsize{\fsize}{#1\fsize}\selectfont}%
  \ifx\svgwidth\undefined%
    \setlength{\unitlength}{495bp}%
    \ifx\svgscale\undefined%
      \relax%
    \else%
      \setlength{\unitlength}{\unitlength * \real{\svgscale}}%
    \fi%
  \else%
    \setlength{\unitlength}{\svgwidth}%
  \fi%
  \global\let\svgwidth\undefined%
  \global\let\svgscale\undefined%
  \makeatother%
  \begin{picture}(1,0.37543273)%
    \lineheight{1}%
    \setlength\tabcolsep{0pt}%
    \put(0,0){\includegraphics[width=\unitlength,page=1]{figures/teaser_single.pdf}}%
    \put(0.88163144,0.30408881){\makebox(0,0)[lt]{\lineheight{1.25}\smash{\begin{tabular}[t]{l}\textbf{\textbf{GGGS}}\end{tabular}}}}%
    \put(0.88163144,0.28303651){\makebox(0,0)[lt]{\lineheight{1.25}\smash{\begin{tabular}[t]{l}F-score $\uparrow$ 0.81\end{tabular}}}}%
    \put(0,0){\includegraphics[width=\unitlength,page=2]{figures/teaser_single.pdf}}%
    \put(0.88163144,0.18947072){\makebox(0,0)[lt]{\lineheight{1.25}\smash{\begin{tabular}[t]{l}\textbf{\textbf{G. Wrapping}}\end{tabular}}}}%
    \put(0.88163144,0.16841842){\makebox(0,0)[lt]{\lineheight{1.25}\smash{\begin{tabular}[t]{l}F-score $\uparrow$ 0.75\end{tabular}}}}%
    \put(0,0){\includegraphics[width=\unitlength,page=3]{figures/teaser_single.pdf}}%
    \put(0.88163144,0.07485263){\makebox(0,0)[lt]{\lineheight{1.25}\smash{\begin{tabular}[t]{l}\textbf{\textbf{Ours}}\end{tabular}}}}%
    \put(0.88163144,0.05380033){\makebox(0,0)[lt]{\lineheight{1.25}\smash{\begin{tabular}[t]{l}F-score $\uparrow$ \textbf{0.88}\end{tabular}}}}%
    \put(0,0){\includegraphics[width=\unitlength,page=4]{figures/teaser_single.pdf}}%
    \put(0.64678133,0.00959051){\makebox(0,0)[t]{\lineheight{1.25}\smash{\begin{tabular}[t]{c}$\tau/2$\end{tabular}}}}%
    \put(0.7497037,0.00959051){\makebox(0,0)[t]{\lineheight{1.25}\smash{\begin{tabular}[t]{c}$2\tau$\end{tabular}}}}%
    \put(0.69824251,0.03649067){\makebox(0,0)[t]{\lineheight{1.25}\smash{\begin{tabular}[t]{c}distance to GT\end{tabular}}}}%
    \put(0,0){\includegraphics[width=\unitlength,page=5]{figures/teaser_single.pdf}}%
    \put(0.60631416,0.31976108){\color[rgb]{0.87843137,0.48235294,0.22352941}\makebox(0,0)[t]{\lineheight{1.25}\smash{\begin{tabular}[t]{c}\textbf{\footnotesize \textbf{High-Parallax}}\end{tabular}}}}%
    \put(0.60631416,0.29917661){\color[rgb]{0.87843137,0.48235294,0.22352941}\makebox(0,0)[t]{\lineheight{1.25}\smash{\begin{tabular}[t]{c}\textbf{\footnotesize \textbf{Neighbor Selection}}\end{tabular}}}}%
    \put(0,0){\includegraphics[width=\unitlength,page=6]{figures/teaser_single.pdf}}%
    \put(0.31836543,0.06151951){\color[rgb]{0.22745098,0.43529412,0.69019608}\makebox(0,0)[t]{\lineheight{1.25}\smash{\begin{tabular}[t]{c}\textbf{\footnotesize \textbf{Edge-Aware}}\end{tabular}}}}%
    \put(0.31836543,0.04093503){\color[rgb]{0.22745098,0.43529412,0.69019608}\makebox(0,0)[t]{\lineheight{1.25}\smash{\begin{tabular}[t]{c}\textbf{\footnotesize \textbf{Patch Weighting}}\end{tabular}}}}%
    \put(0,0){\includegraphics[width=\unitlength,page=7]{figures/teaser_single.pdf}}%
    \put(0.03509499,0.13029035){\color[rgb]{0.33333333,0.33333333,0.33333333}\makebox(0,0)[t]{\lineheight{1.25}\smash{\begin{tabular}[t]{c}\footnotesize RGB\end{tabular}}}}%
    \put(0.03509499,0.10923805){\color[rgb]{0.33333333,0.33333333,0.33333333}\makebox(0,0)[t]{\lineheight{1.25}\smash{\begin{tabular}[t]{c}\footnotesize Images\end{tabular}}}}%
    \put(0,0){\includegraphics[width=\unitlength,page=8]{figures/teaser_single.pdf}}%
  \end{picture}%
\endgroup%

%% file: sec/0_abstract.tex
\begin{abstract}
  The most accurate surface reconstruction methods built on 3D Gaussian Splatting use the multi-view loss of Multi-View Stereo (MVS).
  However, they select neighbor views by camera pose alone and compare small, unweighted patches.
  The depth is thus poorly constrained along camera paths, where adjacent views have a short baseline, and on textureless surfaces.
  Classical MVS addresses these problems with view selection and weighted windows, but not for a geometry that evolves during training.
  We propose to adapt both to the evolving Gaussian geometry.
  First, once the geometry has formed, we select the neighbor views that together triangulate most of the rendered depth at a wide angle.
  Second, we compare patches with a wide bilateral window, which gathers faint texture without crossing intensity edges while the geometry forms, and then narrows to recover curved detail.
  With one set of parameters for every dataset, we reconstruct the most accurate surfaces among the compared methods without monocular priors on object, outdoor, and indoor scenes.
  On textureless rooms, a method with a monocular prior leads, and our loss improves it.

\end{abstract}

%% file: sec/1_intro.tex
\section{Introduction}
\label{sec:intro}
In \ac{3dgs}~\cite{kerbl20233d}, many configurations of the Gaussians
reproduce the same training images, so the Gaussians need not lie on the
surface of the scene. Surface reconstruction methods built on \ac{3dgs} thus
add geometric regularization~\cite{huang20242d, yu2024gaussian,
zhang2026radegs, zhang2026geometrygrounded}. The most accurate of them use the
multi-view loss of \ac{mvs}, which PGSR~\cite{chen2025pgsr} brought to
\ac{3dgs}. This loss compares patches of each view with their projection into
neighbor views through the rendered surface, using the \ac{ncc}.

Later methods~\cite{zhang2026radegs,zhang2026geometrygrounded,gomez2026blobs}
reuse this loss as PGSR formulated it, along with its two limitations. First,
the loss compares each reference view with neighbor views, which PGSR ranks by
camera distance and viewing angle alone. On scenes captured along a path, this
ranking selects the adjacent cameras, whose short baseline constrains the depth
poorly. How well two views constrain the depth of a point depends on the
triangulation angle their rays form at that point. Second, the \ac{ncc} compares
small, unweighted patches. On the textureless walls, floors, and ceilings of
indoor scenes, such a patch cannot tell a correct
depth from a wrong one, and the loss leaves these regions unconstrained.

In this work, we address both limitations without adding monocular priors. For
the first, we re-rank the neighbor views during training by the triangulation
angle they form at the rendered surface. We pick them greedily, so that together
they cover the reference image.
For the second, we widen the window and weight its pixels by their color similarity to its center.
On a textureless wall, the wide window gathers the faint intensity variation that a narrow one sees as constant.
The weights drop the pixels across an intensity edge, which often lie on another surface.
A wide window also spans curved surfaces that a plane does not fit, so we narrow it once the geometry has formed.
We build our method on the rasterizer of GGGS~\cite{zhang2026geometrygrounded}, but our loss can replace the multi-view loss of any Gaussian surface method that renders depth and normals.
Added to RaDe-GS~\cite{zhang2026radegs} and to GeoSVR~\cite{li2025geosvr}, which already uses a monocular depth prior, it makes their surfaces more accurate as well.
To summarize, our contributions are:

\begin{itemize} 
  \item we select the neighbor views of the multi-view loss on the rendered
    depth, by their triangulation angle and their coverage of the reference
    image,

  \item we use a wide, bilaterally weighted \ac{ncc} window while the geometry forms and a narrow one afterwards, with a color term tuned for textureless surfaces, and

  \item we show that, with a single set of parameters, our method reconstructs
    the best surfaces among the compared methods without monocular priors on
    \dtu~\cite{jensen2014large}, \tnt~\cite{knapitsch2017tanks}, and
    \scannetpp~\cite{yeshwanth2023scannet}, trains in about the time of GGGS,
    and renders on par with it on
    \mipnerf~\cite{barron2022mipnerf}.

\end{itemize}

%% file: sec/2_related.tex
\section{Related Work}
\label{sec:related}
We first review novel view synthesis and surface reconstruction with radiance
fields and \ac{3dgs}, and then the multi-view regularization that our method
changes.

\paragraph{Novel View Synthesis}
Neural Radiance Fields (NeRF)~\cite{mildenhall2020nerf} synthesize novel views by ray marching a neural field, and later work extends them to unbounded scenes~\cite{barron2022mipnerf} and speeds them up~\cite{muller2022instant, sun2025sparse}.
\ac{3dgs}~\cite{kerbl20233d} instead rasterizes anisotropic 3D Gaussians and renders in real time, and its successors address aliasing~\cite{yu2024mipsplatting}, organize the primitives~\cite{lu2024scaffoldgs, ren2025octreegs}, or ray-march them~\cite{blanc2025raygaussx}.
These methods optimize a photometric loss alone, so their geometry stays underconstrained and their surfaces are noisy.

\paragraph{Surface Reconstruction}
Neural implicit methods~\cite{yariv2020multiview, oechsle2021unisurf,
wang2021neus, yariv2021volume} constrain the geometry by coupling volume
rendering with a signed distance or occupancy field, and recover fine detail
with hash-grid encodings~\cite{li2023neuralangelo}. Most of them, however,
optimize each scene for hours, even with faster training~\cite{wang2023neus2} or
a baked mesh for rendering~\cite{yariv2023bakedsdf}. In contrast, surface
methods built on \ac{3dgs} keep its speed and change how the Gaussians carry the
surface. Some reshape the primitive. SuGaR~\cite{guedon2024sugar} aligns the
Gaussians with the surface and 2DGS~\cite{huang20242d} replaces them with 2D
surfels, both at a cost in rendering quality. GSDF~\cite{dai2024gsdf} couples
them with a neural signed distance function (SDF). Others redefine the depth
they render. GOF~\cite{yu2024gaussian} and SOF~\cite{radl2025sof} extract the
level set of an opacity field, RaDe-GS~\cite{zhang2026radegs} rasterizes a
planar depth per Gaussian, and GGGS~\cite{zhang2026geometrygrounded} and
Gaussian Wrapping~\cite{gomez2026blobs} build on the stochastic-solid view of
Objects as Volumes~\cite{miller2024objects}. A third group improves the mesh
extraction, with Delaunay meshes in the loop~\cite{guedon2025milo}, kernel
regression~\cite{song2024gvkf}, or per-primitive
confidences~\cite{radl2026confidencebased}. The most accurate of these methods
also add a multi-view loss~\cite{zhang2026radegs, zhang2026geometrygrounded,
gomez2026blobs}.

\paragraph{Multi-View Regularization}
The multi-view loss of Gaussian surface methods comes from \ac{mvs}, which
recovers depth by matching patches across calibrated views and relies on two
principles. First, it selects the source views of a reference image, the counterpart of our
neighbor views, by the
triangulation angle they form at shared scene points, on sparse \ac{sfm}
points~\cite{goesele2007multiview, yao2018mvsnet} or per pixel during
matching~\cite{schonberger2016pixelwise}. Second, it weights the pixels of a
large matching window by their color similarity and distance to the
center~\cite{yoon2006adaptive, bleyer2011patchmatch}, as in the bilateral
\ac{ncc} of COLMAP~\cite{schonberger2016pixelwise}. PGSR~\cite{chen2025pgsr}
brought the multi-view consistency of \ac{mvs} into \ac{3dgs}. It warps patches
between views with the homography induced by the rendered plane, and combines an
\ac{ncc} photometric term with a forward-backward geometric term. Later methods
reuse this loss with the pose-based neighbor ranking and the small
unweighted patches of PGSR, which follow neither principle.

Other methods constrain textureless regions with monocular priors.
GeoSVR~\cite{li2025geosvr} constrains sparse voxels with monocular depth, and
MeshSplatting~\cite{held2026meshsplatting} optimizes a connected mesh of opaque
triangles with monocular depth and normal priors.
Both depend on a pretrained network.
We instead adapt the multi-view loss to the evolving geometry.

%% file: sec/3_method.tex
\section{Method}
\label{sec:method}
Our core idea is to adapt the view selection and the weighted windows of \ac{mvs} to the evolving geometry of \ac{3dgs}.
In \cref{subsec:neighbor-selection}, we select the neighbor views by their triangulation angle on the rendered depth, and in \cref{subsec:bilateral-filtering}, we narrow a color-weighted window once the geometry has formed.
We first review \ac{3dgs}, its depth rasterization, and the multi-view loss we build on.
\subsection{\acs{3dgs} Depth Rasterization}
\label{subsec:depth-rast}
\ac{3dgs}~\cite{kerbl20233d} models the scene as a set of anisotropic 3D Gaussians $G_i$, each with a center, a covariance, an opacity $\alpha_i$, and a view-dependent color $\mathbf{c}_i$ in spherical harmonics.
To render pixel $\mathbf{u}$, the rasterizer projects each Gaussian to a 2D Gaussian $G'_i$, sorts the $M$ Gaussians covering $\mathbf{u}$ by depth, and alpha-blends them front to back:
\begin{equation}
\label{eq:alpha-blend}
  \hat{\mathbf{C}}(\mathbf{u}) = \sum_{i=1}^{M} w_i\,\mathbf{c}_i, \qquad
  w_i = \alpha_i G'_i(\mathbf{u})
        \prod_{j=1}^{i-1}\big(1-\alpha_j G'_j(\mathbf{u})\big).
\end{equation}
During optimization, adaptive density control, or densification, clones, splits, and prunes the Gaussians.

\begin{figure*}[t]
  \centering
  {\fontsize{8pt}{9.6pt}\selectfont\def\svgwidth{\textwidth}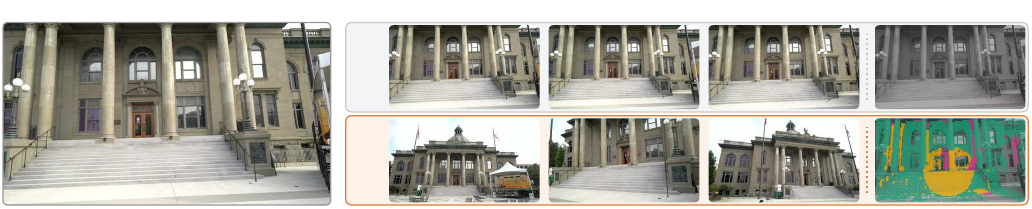}
  \caption{\textbf{Neighbor view selection.}
    The first three neighbors of a reference view under the pose ranking of PGSR (top) and ours (bottom), with their triangulation scores $Q$ and the cumulative coverage $\bar q$ that our greedy selection maximizes (right), colored by the covering neighbor, with its mean over the image as the percentage covered.
    The pose ranking picks adjacent frames, which triangulate the facade at about $1^\circ$.
    Ours picks wider-baseline views, which cover most of the reference at a larger angle.
}
  \label{fig:neighbor-selection}
\end{figure*}

To constrain the geometry, we add a multi-view loss built on that of PGSR~\cite{chen2025pgsr}.
This loss requires a depth map whose surface depends on the Gaussians, not on the view.
Alpha-blending the depths of the Gaussians with the weights of \cref{eq:alpha-blend} does not give such a depth map, because each weight depends on the Gaussians sorted in front of it in each view.
We thus build on the rasterizer of GGGS~\cite{zhang2026geometrygrounded}, which models each Gaussian $i$ as a stochastic solid~\cite{miller2024objects} with vacancy $v_i(\mathbf{x})=\sqrt{1-\alpha_i G_i(\mathbf{x})}$, the probability that $\mathbf{x}$ lies outside it.
GGGS computes the transmittance at depth $t$ on the ray of pixel $\mathbf{u}$ as
\begin{equation}
\label{eq:transmittance}
  T(t)=\prod_i T_i(t), \qquad
  T_i(t)=
  \begin{cases}
    v_i(t), & t\le t_i^*,\\
    v_i(t_i^*)^2/v_i(t), & t>t_i^*,
  \end{cases}
\end{equation}
where $v_i(t)$ is the vacancy at depth $t$ and $t_i^*$ is the depth at which $G_i$ peaks along the ray.
The rasterizer searches for the median depth $D(\mathbf{u})=\min\{t : T(t)\le 0.5\}$ near an initial depth.
Pixels where it finds none have no depth.
Where no Gaussian along the ray peaks in front of $t$, \cref{eq:transmittance} reduces the transmittance to the product of the vacancies, a field defined in 3D.
Where this holds at the median depth, the surface lies on the 0.5 level set of this field, which is the same in every view.

\subsection{Multi-View Loss}
\label{subsec:mv-loss}
PGSR~\cite{chen2025pgsr} requires the rendered depth to agree with a neighbor view, in geometry and in appearance, through two loss terms.
A geometric term $\mathcal{L}_{\mathrm{gc}}$ penalizes the forward-backward reprojection error between the two depth maps and down-weights the pixels where this error is large.
A photometric term $\mathcal{L}_{\mathrm{pc}}$ warps an image patch of the reference view into the neighbor view through the plane of the rendered surface and compares the two patches with the \ac{ncc}.

At each iteration, we pair a reference view with index $r$ and a neighbor view with index $n$, drawn at random from the neighbor set $\mathcal{N}(r)$ of \cref{subsec:neighbor-selection}.
Let $\bK_r,\bK_n$ be the intrinsic matrices of the two views, $(\bW_{rn},\bt_{rn})$ the rotation and translation from the reference camera frame to the neighbor one, and $D_r,D_n$ the depth maps of \cref{subsec:depth-rast} rendered in the two views.
Pixel $\mathbf{u}$ of the reference view back-projects to $\mathbf{x}_r=D_r(\mathbf{u})\,\bK_r^{-1}[\mathbf{u},1]^\top$.

For the geometric term $\mathcal{L}_{\mathrm{gc}}$, we project $\mathbf{x}_r$ into the neighbor view at $\mathbf{u}_n$, back-project $\mathbf{u}_n$ with the neighbor depth, and project the resulting point back into the reference view at $\mathbf{u}'$.
The forward-backward reprojection error $\phi$ measures in pixels how far the two depth maps disagree:
\begin{equation}
\label{eq:reprojection}
\begin{aligned}
  \mathbf{u}_n&=\pi\big(\bK_n(\bW_{rn}\mathbf{x}_r+\bt_{rn})\big),\\
  \mathbf{u}'&=\pi\Big(\bK_r\bW_{rn}^\top\big(D_n(\mathbf{u}_n)\,\bK_n^{-1}[\mathbf{u}_n,1]^\top-\bt_{rn}\big)\Big),\\
  \phi(\mathbf{u})&=\lVert\mathbf{u}-\mathbf{u}'\rVert_2,
\end{aligned}
\end{equation}
where $\pi$ is the perspective division.
To discount occluded pixels, we weight $\phi$ by $\gamma$:
\begin{equation}
  \mathcal{L}_{\mathrm{gc}}=\frac{1}{|\mathcal{U}_{\mathrm{g}}|}\sum_{\mathbf{u}\in\mathcal{U}_{\mathrm{g}}}\gamma(\mathbf{u})\,\phi(\mathbf{u}),
  \qquad
  \gamma(\mathbf{u})=\exp\!\big(-\phi(\mathbf{u})\big),
\end{equation}
where $\mathcal{U}_{\mathrm{g}}$ holds the pixels with a depth in both views and $\phi<1$\,px.
We stop the gradient through $\gamma$.

For the photometric term $\mathcal{L}_{\mathrm{pc}}$, we render the normal $\hat{\mathbf{N}}_r(\mathbf{u})$ in the reference camera frame by alpha-blending the normals of the Gaussians with the weights of \cref{eq:alpha-blend}~\cite{zhang2026radegs}.
The plane through $\mathbf{x}_r$ with this normal induces the homography
\begin{equation}
  \bH_{rn}(\mathbf{u})=\bK_n\Big(\bW_{rn}+
  \frac{\bt_{rn}\hat{\mathbf{N}}_r(\mathbf{u})^\top}{\hat{\mathbf{N}}_r(\mathbf{u})^\top\mathbf{x}_r}\Big)\bK_r^{-1}.
\end{equation}
Let $\mathbf{s}_k$ be the samples of a square window centered at $\mathbf{u}$.
The patch $\mathbf{P}_r(\mathbf{u})$ holds the values of the reference image at $\mathbf{s}_k$, and its warp $\mathbf{P}_n(\bH_{rn}\mathbf{u})$ holds the values of the neighbor image at $\pi(\bH_{rn}(\mathbf{u})[\mathbf{s}_k,1]^\top)$:
\begin{equation}
  \mathcal{L}_{\mathrm{pc}}=\frac{1}{|\mathcal{U}_{\mathrm{p}}|}\sum_{\mathbf{u}\in\mathcal{U}_{\mathrm{p}}}
  \gamma(\mathbf{u})\Big(1-\mathrm{NCC}^2\big(\mathbf{P}_r(\mathbf{u}),\mathbf{P}_n(\bH_{rn}\mathbf{u})\big)\Big),
\end{equation}
where $\mathcal{U}_{\mathrm{p}}$ is the set of pixels of $\mathcal{U}_{\mathrm{g}}$ whose patches pass variance~\cite{zhang2026geometrygrounded} and \ac{ncc} thresholds.

The neighbor view limits how well both terms constrain the depth, and the patch limits $\mathcal{L}_{\mathrm{pc}}$.
We address the first limit in \cref{subsec:neighbor-selection} and the second in \cref{subsec:bilateral-filtering}.

\subsection{Multi-View Neighbor Selection}
\label{subsec:neighbor-selection}
The multi-view loss constrains the depth of a reference view through its neighbor views, and each neighbor constrains it only as much as its parallax allows.
\ac{mvs} methods~\cite{goesele2007multiview, schonberger2016pixelwise} face the same problem when they choose the source views of a reference image, and rank them by the triangulation angle that the two views form at the scene points they share.
Previous work~\cite{chen2025pgsr,zhang2026radegs,gomez2026blobs,zhang2026geometrygrounded} ranks the neighbors of the multi-view loss by camera pose alone and does not measure this angle.
We rank them by the triangulation angle instead, measured on the rendered depth, and choose them so that together they cover the reference image.

\paragraph{Pose Ranking}
Let $\mathbf{o}_r,\mathbf{o}_n$ be the centers of the reference view and of a training view with index $n$, and $\angle(\cdot,\cdot)$ the angle between two vectors.
The two views lie at the distance $d_{rn}=\lVert\mathbf{o}_r-\mathbf{o}_n\rVert$, and their optical axes form the angle $\beta_{rn}$.
Given the thresholds $\beta_{\max}$, $\delta_{\min}$, and $\delta_{\max}$, the pose test of PGSR admits the candidates
\begin{equation}
\label{eq:pose-test}
  \mathcal{C}(r)=\big\{n:\ \beta_{rn}<\beta_{\max},\
  \delta_{\min}<d_{rn}<\delta_{\max}\big\}.
\end{equation}
PGSR sorts these candidates by $d_{rn}$, then by $\beta_{rn}$, and keeps the first $K$ as $\mathcal{N}(r)$, with $K$ the number of neighbors per view.
The pose ranking thus favors the closest views, which give the least parallax.
On scenes captured along a path, these are the adjacent frames.
For such a neighbor, a large error in $D_r(\mathbf{u})$ moves the projection $\mathbf{u}_n$ of \cref{eq:reprojection} by less than a pixel, and both loss terms barely penalize it.

\paragraph{Triangulation Score}
We score a candidate by the depth precision it gives where $\mathcal{L}_{\mathrm{pc}}$ is active.
For fixed pixel noise and distances to the cameras, a first-order analysis~\cite{hartley2004multiple} gives a depth precision that grows with the squared sine of the triangulation angle.
\ac{mvs} methods evaluate this angle on sparse \ac{sfm} points~\cite{goesele2007multiview}, which are scarce on textureless surfaces, or per pixel inside their depth search~\cite{schonberger2016pixelwise}, whereas the loss needs one neighbor set per view.
The rendered depth instead gives the angle at every pixel the loss uses.

We keep the pose test, which excludes oblique views, where the homography warp degrades.
Candidate $n\in\mathcal{C}(r)$ sees the back-projected point $\mathbf{x}_r$ of \cref{subsec:mv-loss}, with the camera centers in the reference camera frame, under the triangulation angle
\begin{equation}
  \theta_n(\mathbf{u})=\angle\big(\mathbf{o}_r-\mathbf{x}_r,\
  \mathbf{o}_n-\mathbf{x}_r\big),
\end{equation}
and we score the pair over $\mathcal{U}_{\mathrm{p}}(r,n)$, the set $\mathcal{U}_{\mathrm{p}}$ of \cref{subsec:mv-loss} computed for this pair:
\begin{equation}
  Q(r,n)=\sum_{\mathbf{u}\in\mathcal{U}_{\mathrm{p}}(r,n)}\sin^2\theta_n(\mathbf{u}).
\end{equation}
With $Q$, we favor a neighbor that sees many pixels at a wide angle, as in \cref{fig:neighbor-selection}.
A neighbor that sees another part of the scene, or whose depth disagrees with the reference, scores zero on those pixels, since they fall outside $\mathcal{U}_{\mathrm{p}}(r,n)$.

\paragraph{Coverage Selection}
Keeping the $K$ candidates with the highest $Q$ often selects views that cover the same region of the reference image, such as a strip of floor, and leaves the rest of it without a neighbor.
We instead pick the neighbors that, together, triangulate as much of the reference image as possible.
Goesele \etal~\cite{goesele2007multiview} grow the set of source views greedily, with an angle weight that saturates at a maximum angle, on the shared \ac{sfm} points.
We grow ours on every pixel of the rendered depth.

So that a covered pixel stops rewarding ever wider views, we saturate the score at $\theta_{\mathrm{sat}}$:
\begin{equation}
  q_n(\mathbf{u})=\begin{cases}
    \min\!\Big(1,\ \dfrac{\sin^2\theta_n(\mathbf{u})}{\sin^2\theta_{\mathrm{sat}}}\Big),
      & \mathbf{u}\in\mathcal{U}_{\mathrm{p}}(r,n),\\
    0, & \text{otherwise}.
  \end{cases}
\end{equation}
Let $\bar q(\mathbf{u})$ be the best value of pixel $\mathbf{u}$ over the views selected so far.
Starting from an empty $\mathcal{N}(r)$ and $\bar q=0$, we add the candidate that most increases the sum of $\bar q$:
\begin{equation}
  n^\ast=\argmax_{n\in\mathcal{C}(r)\setminus\mathcal{N}(r)}\
  \sum_{\mathbf{u}}\big[q_n(\mathbf{u})-\bar q(\mathbf{u})\big]_+,
\end{equation}
where $[\cdot]_+$ clamps negative values to zero.
We add $n^\ast$ to $\mathcal{N}(r)$ and repeat until $\mathcal{N}(r)$ holds $K$ views or no candidate remains.

We select the neighbors on the depth that the loss optimizes.
A wide-baseline candidate turns a depth error into a larger $\phi$ than an adjacent frame does, so a wrong depth would drop its pixels from $\mathcal{U}_{\mathrm{p}}(r,n)$.
We thus keep the pose ranking while densification reshapes the geometry, and then run this selection once, to replace the $\mathcal{N}(r)$ of PGSR.
By then, our neighbors accept nearly as many pixels as the adjacent frames, at much wider angles, as the supplementary shows.

\begin{figure}[t]
  \centering
  {\fontsize{8pt}{9.6pt}\selectfont\def\svgwidth{\linewidth}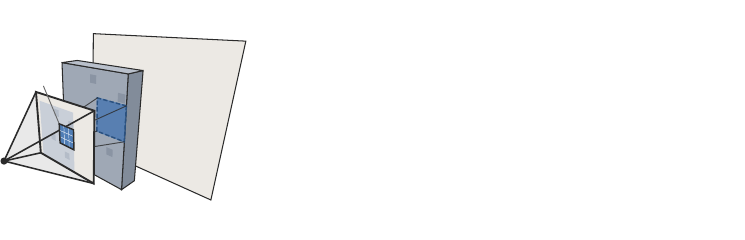}
  \caption{\textbf{Bilateral \ac{ncc} window.}
  $\mathbf{P}_r$ is a reference patch around a pixel, and $\bH_{rn}$ is the homography that the plane rendered at that pixel induces toward a neighbor view $n$ (dashed outline).
  (a) A narrow window on a textureless surface gives the \ac{ncc} too little signal.
  (b) A wide window gathers the faint intensity variation of the surface but also reaches the background behind an edge, off the plane of $\bH_{rn}$.
  (c) Our bilateral weights keep the samples close in intensity to the center and drop the background.}
  \label{fig:bilateral}
\end{figure}

\subsection{Bilateral \acs{ncc}}
\label{subsec:bilateral-filtering}
The photometric term $\mathcal{L}_{\mathrm{pc}}$ constrains the depth where its \ac{ncc} window has enough texture to distinguish the correct warp from a wrong one, and where the surface it covers lies on the plane of $\bH_{rn}$.
Previous work~\cite{chen2025pgsr,zhang2026radegs,gomez2026blobs,zhang2026geometrygrounded} compares narrow, unweighted windows.
On a textureless wall, such a window has too little texture, as in \cref{fig:bilateral}.
A wide window gathers the faint intensity variation of the wall, but across depth edges and on curved surfaces it spans geometry that the plane of $\bH_{rn}$ does not fit.
To drop the samples across intensity edges, we weight each sample of the window by its similarity to the center pixel in intensity and position, with a bilateral filter~\cite{yoon2006adaptive, schonberger2016pixelwise}.
To fit curved surfaces, we narrow the window once densification ends.

We compute the weights on the reference image alone, since weights on the warped patch would depend on the depth being optimized.
Let $I_r$ be the grayscale reference image in $[0,1]$, and $\mathbf{s}_k$, $k=1,\dots,\ell^2$, the samples of the $\ell\times\ell$ window of the patch $\mathbf{P}_r(\mathbf{u})$ of \cref{subsec:mv-loss}.
Sample $k$ receives the weight
\begin{equation}
  \kappa_k=\exp\Big(-\frac{\big(I_r(\mathbf{s}_k)-I_r(\mathbf{u})\big)^2}{2\sigma_{\mathrm{c}}^2}
  -\frac{\lVert\mathbf{s}_k-\mathbf{u}\rVert^2}{2\sigma_{\mathrm{s}}^2}\Big),
\end{equation}
where $\sigma_{\mathrm{c}}$ and $\sigma_{\mathrm{s}}$ set how fast the weight decays with the intensity difference and with the distance, measured in reference pixels.
We apply the same $\kappa_k$ to both patches.
We replace the \ac{ncc} in $\mathcal{L}_{\mathrm{pc}}$ with the weighted \ac{ncc}
\begin{equation}
\begin{gathered}
  \mathrm{NCC}_\kappa=\frac{\sum_k\kappa_k(a_k-\bar a)(b_k-\bar b)}
  {\sqrt{\sum_k\kappa_k(a_k-\bar a)^2\,\sum_k\kappa_k(b_k-\bar b)^2}},\\
  \bar a=\frac{\sum_k\kappa_k a_k}{\sum_k\kappa_k},\qquad
  \bar b=\frac{\sum_k\kappa_k b_k}{\sum_k\kappa_k},
\end{gathered}
\end{equation}
where $a_k$ and $b_k$ are the $k$-th values of $\mathbf{P}_r(\mathbf{u})$ and $\mathbf{P}_n(\bH_{rn}\mathbf{u})$.
The variance test of $\mathcal{L}_{\mathrm{pc}}$ uses the weighted variances of the two patches.

So that the weights cut the window even at faint intensity edges, we set $\sigma_{\mathrm{c}}$ to a few gray levels, far below its value in COLMAP~\cite{schonberger2016pixelwise}, yet above the intensity variation of a wall.
On a wall, intensities vary less than $\sigma_{\mathrm{c}}$, and the window keeps most of its support.
At an intensity edge or on texture, the samples that differ from the center lose their weight, so the weights keep the wide support mostly on textureless surfaces.
The variance test then removes almost only nearly constant patches, with details in the supplementary.

\begin{table*}[t]
  \centering
  \renewcommand{\arraystretch}{0.85}  %
  \resizebox{\linewidth}{!}{\input{tables/dtu}}
  \caption{\textbf{Surface reconstruction on \dtu.}
  Chamfer distance in mm ($\downarrow$), with the \colorbox{firstcolor}{\textbf{first}}, \colorbox{secondcolor}{\underline{second}}, and \colorbox{thirdcolor}{third} best results.}
  \label{tab:dtu}
\end{table*}

\begin{table*}[t]
  \centering
  \renewcommand{\arraystretch}{0.85}  %
  \input{tables/tnt}
  \caption{\textbf{Surface reconstruction on \tnt.}
  F-score ($\uparrow$), with the \colorbox{firstcolor}{\textbf{first}}, \colorbox{secondcolor}{\underline{second}}, and \colorbox{thirdcolor}{third} best results.}
  \label{tab:tnt}
\end{table*}

Intensity edges mark many depth edges, but a curved surface of uniform intensity still breaks the plane assumption over a wide window.
The bilateral weights keep most of it.
We thus use a wide bilateral window only while the geometry forms and textureless surfaces need support.
To recover fine detail, we switch to a narrow window once densification ends, at the same iteration as the neighbor selection, and keep the weights, which still drop the samples across edges and raise the F-score on \tnt (\cref{tab:ablation-window}).

\subsection{Training Loss}
\label{subsec:losses}
Besides the multi-view terms, we optimize the photometric loss $\mathcal{L}_{\mathrm{c}}$ of PGSR~\cite{chen2025pgsr}, an $L_1$ and an \acs{ssim} loss with a per-image exposure correction.
To align the rendered normals with the normals of the depth map $D$ of \cref{subsec:depth-rast}, we add the depth-normal loss $\mathcal{L}_{\mathrm{dn}}$ of 2DGS~\cite{huang20242d}.
The total loss is
\begin{equation}
  \mathcal{L}=\mathcal{L}_{\mathrm{c}}+\lambda_{\mathrm{dn}}\mathcal{L}_{\mathrm{dn}}
  +\lambda_{\mathrm{pc}}\mathcal{L}_{\mathrm{pc}}+\lambda_{\mathrm{gc}}\mathcal{L}_{\mathrm{gc}},
\end{equation}
where $\lambda_{\mathrm{dn}}$, $\lambda_{\mathrm{pc}}$, and $\lambda_{\mathrm{gc}}$ are hyperparameters that control the influence of the three regularization terms.

%% file: figures/neighbor_coverage.pdf_tex
\begingroup%
  \makeatletter%
  \providecommand\color[2][]{%
    \errmessage{(Inkscape) Color is used for the text in Inkscape, but the package 'color.sty' is not loaded}%
    \renewcommand\color[2][]{}%
  }%
  \providecommand\transparent[1]{%
    \errmessage{(Inkscape) Transparency is used (non-zero) for the text in Inkscape, but the package 'transparent.sty' is not loaded}%
    \renewcommand\transparent[1]{}%
  }%
  \providecommand\rotatebox[2]{#2}%
  \newcommand*\fsize{\dimexpr\f@size pt\relax}%
  \newcommand*\lineheight[1]{\fontsize{\fsize}{#1\fsize}\selectfont}%
  \ifx\svgwidth\undefined%
    \setlength{\unitlength}{495bp}%
    \ifx\svgscale\undefined%
      \relax%
    \else%
      \setlength{\unitlength}{\unitlength * \real{\svgscale}}%
    \fi%
  \else%
    \setlength{\unitlength}{\svgwidth}%
  \fi%
  \global\let\svgwidth\undefined%
  \global\let\svgscale\undefined%
  \makeatother%
  \begin{picture}(1,0.20174545)%
    \lineheight{1}%
    \setlength\tabcolsep{0pt}%
    \put(0,0){\includegraphics[width=\unitlength,page=1]{figures/neighbor_coverage.pdf}}%
    \put(0.16169697,0.19014141){\makebox(0,0)[t]{\lineheight{1.25}\smash{\begin{tabular}[t]{c}Reference\end{tabular}}}}%
    \put(0.45018182,0.19014141){\color[rgb]{0.08627451,0.49411765,0.37254902}\makebox(0,0)[t]{\lineheight{1.25}\smash{\begin{tabular}[t]{c}Neighbor 1\end{tabular}}}}%
    \put(0.60509091,0.19014141){\color[rgb]{0.72156863,0.5372549,0.00784314}\makebox(0,0)[t]{\lineheight{1.25}\smash{\begin{tabular}[t]{c}Neighbor 2\end{tabular}}}}%
    \put(0.76024242,0.19014141){\color[rgb]{0.7254902,0.12941176,0.43137255}\makebox(0,0)[t]{\lineheight{1.25}\smash{\begin{tabular}[t]{c}Neighbor 3\end{tabular}}}}%
    \put(0.92145455,0.19014141){\makebox(0,0)[t]{\lineheight{1.25}\smash{\begin{tabular}[t]{c}Cumulative $\bar q$\end{tabular}}}}%
    \put(0,0){\includegraphics[width=\unitlength,page=2]{figures/neighbor_coverage.pdf}}%
    \put(0.34875524,0.12152626){\color[rgb]{0.29019608,0.30980392,0.34117647}\rotatebox{90}{\makebox(0,0)[lt]{\lineheight{1.25}\smash{\begin{tabular}[t]{l}Pose\end{tabular}}}}}%
    \put(0.36620979,0.11194293){\color[rgb]{0.29019608,0.30980392,0.34117647}\rotatebox{90}{\makebox(0,0)[lt]{\lineheight{1.25}\smash{\begin{tabular}[t]{l}ranking\end{tabular}}}}}%
    \put(0.41517947,0.10252121){\makebox(0,0)[t]{\lineheight{1.25}\smash{\begin{tabular}[t]{c}$Q=39$\end{tabular}}}}%
    \put(0.57018211,0.10252121){\makebox(0,0)[t]{\lineheight{1.25}\smash{\begin{tabular}[t]{c}$Q=33$\end{tabular}}}}%
    \put(0.72518465,0.10252121){\makebox(0,0)[t]{\lineheight{1.25}\smash{\begin{tabular}[t]{c}$Q=70$\end{tabular}}}}%
    \put(0.93715,0.10252121){\makebox(0,0)[t]{\lineheight{1.25}\smash{\begin{tabular}[t]{c}1\% covered\end{tabular}}}}%
    \put(0.35749009,0.0287356){\color[rgb]{0.87843137,0.48235294,0.22352941}\rotatebox{90}{\makebox(0,0)[lt]{\lineheight{1.25}\smash{\begin{tabular}[t]{l}\textbf{Ours}\end{tabular}}}}}%
    \put(0.42739766,0.01219393){\makebox(0,0)[t]{\lineheight{1.25}\smash{\begin{tabular}[t]{c}$Q=11.6$k\end{tabular}}}}%
    \put(0.58240024,0.01219393){\makebox(0,0)[t]{\lineheight{1.25}\smash{\begin{tabular}[t]{c}$Q=30.1$k\end{tabular}}}}%
    \put(0.73740284,0.01219393){\makebox(0,0)[t]{\lineheight{1.25}\smash{\begin{tabular}[t]{c}$Q=57.3$k\end{tabular}}}}%
    \put(0.93191362,0.01219393){\makebox(0,0)[t]{\lineheight{1.25}\smash{\begin{tabular}[t]{c}70\% covered\end{tabular}}}}%
  \end{picture}%
\endgroup%

%% file: figures/bilateral_schedule.pdf_tex
\begingroup%
  \makeatletter%
  \providecommand\color[2][]{%
    \errmessage{(Inkscape) Color is used for the text in Inkscape, but the package 'color.sty' is not loaded}%
    \renewcommand\color[2][]{}%
  }%
  \providecommand\transparent[1]{%
    \errmessage{(Inkscape) Transparency is used (non-zero) for the text in Inkscape, but the package 'transparent.sty' is not loaded}%
    \renewcommand\transparent[1]{}%
  }%
  \providecommand\rotatebox[2]{#2}%
  \newcommand*\fsize{\dimexpr\f@size pt\relax}%
  \newcommand*\lineheight[1]{\fontsize{\fsize}{#1\fsize}\selectfont}%
  \ifx\svgwidth\undefined%
    \setlength{\unitlength}{357.48001099bp}%
    \ifx\svgscale\undefined%
      \relax%
    \else%
      \setlength{\unitlength}{\unitlength * \real{\svgscale}}%
    \fi%
  \else%
    \setlength{\unitlength}{\svgwidth}%
  \fi%
  \global\let\svgwidth\undefined%
  \global\let\svgscale\undefined%
  \makeatother%
  \begin{picture}(1,0.32169631)%
    \lineheight{1}%
    \setlength\tabcolsep{0pt}%
    \put(0,0){\includegraphics[width=\unitlength,page=1]{figures/bilateral_schedule.pdf}}%
    \put(0.05045537,0.22124378){\color[rgb]{0.16862745,0.16862745,0.16862745}\makebox(0,0)[t]{\lineheight{1.25}\smash{\begin{tabular}[t]{c}$\mathbf{P}_r$\end{tabular}}}}%
    \put(0,0){\includegraphics[width=\unitlength,page=2]{figures/bilateral_schedule.pdf}}%
    \put(0.10270052,0.29303716){\color[rgb]{0.16470588,0.31764706,0.50196078}\makebox(0,0)[t]{\lineheight{1.25}\smash{\begin{tabular}[t]{c}$\mathbf{H}_{rn}$\end{tabular}}}}%
    \put(0,0){\includegraphics[width=\unitlength,page=3]{figures/bilateral_schedule.pdf}}%
    \put(0.25282241,0.29303716){\color[rgb]{0.41568627,0.41568627,0.41568627}\makebox(0,0)[t]{\lineheight{1.25}\smash{\begin{tabular}[t]{c}\textit{no texture}\end{tabular}}}}%
    \put(0,0){\includegraphics[width=\unitlength,page=4]{figures/bilateral_schedule.pdf}}%
    \put(0.38378871,0.22124378){\color[rgb]{0.16862745,0.16862745,0.16862745}\makebox(0,0)[t]{\lineheight{1.25}\smash{\begin{tabular}[t]{c}$\mathbf{P}_r$\end{tabular}}}}%
    \put(0,0){\includegraphics[width=\unitlength,page=5]{figures/bilateral_schedule.pdf}}%
    \put(0.43603384,0.29303716){\color[rgb]{0.16470588,0.31764706,0.50196078}\makebox(0,0)[t]{\lineheight{1.25}\smash{\begin{tabular}[t]{c}$\mathbf{H}_{rn}$\end{tabular}}}}%
    \put(0,0){\includegraphics[width=\unitlength,page=6]{figures/bilateral_schedule.pdf}}%
    \put(0.58615573,0.29303716){\color[rgb]{0.83921569,0.15294118,0.15686275}\makebox(0,0)[t]{\lineheight{1.25}\smash{\begin{tabular}[t]{c}\textit{off the plane}\end{tabular}}}}%
    \put(0,0){\includegraphics[width=\unitlength,page=7]{figures/bilateral_schedule.pdf}}%
    \put(0.71712144,0.22124341){\color[rgb]{0.16862745,0.16862745,0.16862745}\makebox(0,0)[t]{\lineheight{1.25}\smash{\begin{tabular}[t]{c}$\mathbf{P}_r$\end{tabular}}}}%
    \put(0,0){\includegraphics[width=\unitlength,page=8]{figures/bilateral_schedule.pdf}}%
    \put(0.7693667,0.29303692){\color[rgb]{0.16470588,0.31764706,0.50196078}\makebox(0,0)[t]{\lineheight{1.25}\smash{\begin{tabular}[t]{c}$\mathbf{H}_{rn}$\end{tabular}}}}%
    \put(0,0){\includegraphics[width=\unitlength,page=9]{figures/bilateral_schedule.pdf}}%
    \put(0.91948889,0.29303692){\color[rgb]{0.41568627,0.41568627,0.41568627}\makebox(0,0)[t]{\lineheight{1.25}\smash{\begin{tabular}[t]{c}\textit{dropped}\end{tabular}}}}%
    \put(0,0){\includegraphics[width=\unitlength,page=10]{figures/bilateral_schedule.pdf}}%
    \put(0.77023765,0.05884554){\color[rgb]{0.22745098,0.43529412,0.69019608}\makebox(0,0)[t]{\lineheight{1.25}\smash{\begin{tabular}[t]{c}$\kappa_k$\end{tabular}}}}%
    \put(0.16666667,0.00975488){\makebox(0,0)[t]{\lineheight{1.25}\smash{\begin{tabular}[t]{c}(a) Narrow (PGSR)\end{tabular}}}}%
    \put(0.5,0.00975488){\makebox(0,0)[t]{\lineheight{1.25}\smash{\begin{tabular}[t]{c}(b) Wide\end{tabular}}}}%
    \put(0.83333329,0.00975488){\makebox(0,0)[t]{\lineheight{1.25}\smash{\begin{tabular}[t]{c}(c) Bilateral (ours)\end{tabular}}}}%
  \end{picture}%
\endgroup%

%% file: tables/dtu.tex
\begin{tabular}{lcccccccccccccccc}
\toprule
Method & 24 & 37 & 40 & 55 & 63 & 65 & 69 & 83 & 97 & 105 & 106 & 110 & 114 & 118 & 122 & Mean \\
\midrule
\multicolumn{17}{l}{\textit{Explicit}} \\
PGSR~\cite{chen2025pgsr} & \first{0.34} & 0.54 & 0.44 & 0.37 & \first{0.78} & 0.57 & 0.49 & 1.06 & \second{0.63} & \third{0.59} & 0.47 & \first{0.50} & \second{0.30} & \third{0.37} & \third{0.34} & 0.52 \\
RaDe-GS~\cite{zhang2026radegs} & \second{0.37} & \second{0.50} & \second{0.28} & \second{0.31} & \first{0.78} & 0.48 & 0.46 & 1.05 & \third{0.64} & \second{0.52} & \third{0.33} & \second{0.57} & \third{0.31} & \second{0.33} & \third{0.34} & \second{0.48} \\
CoMe~\cite{radl2026confidencebased} & 0.43 & 0.70 & \third{0.34} & 0.39 & 0.92 & 0.70 & 0.67 & \second{1.03} & 1.19 & \first{0.50} & 0.49 & 1.05 & 0.47 & 0.41 & 0.40 & 0.65 \\
GGGS~\cite{zhang2026geometrygrounded} & \second{0.37} & \second{0.50} & \first{0.27} & \second{0.31} & \third{0.81} & \second{0.43} & \second{0.42} & 1.05 & \third{0.64} & \second{0.52} & \second{0.32} & \third{0.58} & \second{0.30} & \first{0.31} & \second{0.33} & \second{0.48} \\
Gaussian Wrapping~\cite{gomez2026blobs} & \third{0.40} & \third{0.51} & \first{0.27} & \third{0.32} & \third{0.81} & \third{0.46} & \third{0.45} & \third{1.04} & 0.65 & \second{0.52} & \third{0.33} & 0.59 & 0.32 & \second{0.33} & \third{0.34} & \third{0.49} \\
MeshSplatting~\cite{held2026meshsplatting} & 0.80 & 0.74 & 0.75 & 0.62 & 0.95 & 1.02 & 0.86 & 1.11 & 1.16 & 0.60 & 0.70 & 0.93 & 0.65 & 0.66 & 0.64 & 0.81 \\
\cmidrule{1-17}
\textbf{Ours} & \second{0.37} & \first{0.48} & \first{0.27} & \first{0.30} & \second{0.80} & \first{0.41} & \first{0.40} & \first{1.02} & \first{0.62} & \first{0.50} & \first{0.30} & \second{0.57} & \first{0.29} & \first{0.31} & \first{0.32} & \first{0.46} \\
\midrule
\multicolumn{17}{l}{\textit{Depth prior}} \\
GeoSVR~\cite{li2025geosvr} & 0.32 & 0.51 & 0.30 & 0.33 & 0.71 & 0.48 & 0.42 & 1.03 & 0.62 & 0.56 & 0.33 & 0.46 & 0.30 & 0.34 & 0.32 & 0.47 \\
\bottomrule
\end{tabular}

%% file: tables/tnt.tex
\begin{tabular}{lccccccc}
\toprule
Method & Barn & Caterpillar & Courthouse & Ignatius & Meetingroom & Truck & Mean \\
\midrule
\multicolumn{8}{l}{\textit{Explicit}} \\
PGSR~\cite{chen2025pgsr} & 0.66 & 0.44 & 0.20 & \second{0.81} & 0.33 & \third{0.66} & 0.52 \\
RaDe-GS~\cite{zhang2026radegs} & \third{0.69} & 0.41 & 0.18 & \third{0.80} & \third{0.40} & 0.62 & 0.52 \\
CoMe~\cite{radl2026confidencebased} & 0.53 & 0.47 & 0.33 & 0.78 & 0.37 & 0.63 & 0.52 \\
GGGS~\cite{zhang2026geometrygrounded} & \second{0.70} & \second{0.56} & \second{0.38} & \second{0.81} & \second{0.42} & \second{0.70} & \second{0.60} \\
Gaussian Wrapping~\cite{gomez2026blobs} & 0.65 & \third{0.50} & \third{0.35} & 0.75 & 0.39 & 0.61 & \third{0.54} \\
MeshSplatting~\cite{held2026meshsplatting} & 0.35 & 0.28 & 0.22 & 0.51 & 0.20 & 0.48 & 0.34 \\
\cmidrule{1-8}
\textbf{Ours} & \first{0.74} & \first{0.59} & \first{0.45} & \first{0.88} & \first{0.48} & \first{0.71} & \first{0.64} \\
\midrule
\multicolumn{8}{l}{\textit{Depth prior}} \\
GeoSVR~\cite{li2025geosvr} & 0.68 & 0.49 & 0.34 & 0.83 & 0.37 & 0.66 & 0.56 \\
\bottomrule
\end{tabular}

%% file: sec/4_experiments.tex
\section{Experiments}
\label{sec:experiments}
On object, outdoor, and indoor scenes, we reconstruct the most accurate surfaces among the compared methods without monocular priors and render on par with the other surface reconstruction baselines.

\paragraph{Datasets and Baselines}
We evaluate surface reconstruction with the official protocol of each benchmark: the Chamfer distance in millimeters on the 15 object scans of \dtu~\cite{jensen2014large}, the F-score on six large scenes of \tnt~\cite{knapitsch2017tanks}, and the F-score at 5\,cm against the laser scan on six textureless indoor scenes of \scannetpp~\cite{yeshwanth2023scannet}.
For novel view synthesis, we report \acs{psnr}, \acs{ssim}, and \acs{lpips} on the nine scenes of \mipnerf~\cite{barron2022mipnerf} with its standard split.

We compare with the Gaussian surface reconstruction methods of \cref{sec:related}: PGSR~\cite{chen2025pgsr}, GGGS~\cite{zhang2026geometrygrounded}, Gaussian Wrapping~\cite{gomez2026blobs}, RaDe-GS~\cite{zhang2026radegs}, and CoMe~\cite{radl2026confidencebased}.
For novel view synthesis, we add 3DGS~\cite{kerbl20233d}, Mip-Splatting~\cite{yu2024mipsplatting}, and RayGaussX~\cite{blanc2025raygaussx}, which do not regularize the geometry.
GeoSVR~\cite{li2025geosvr} relies on a monocular depth prior, so we list it separately and do not rank it.
We run MeshSplatting~\cite{held2026meshsplatting} without its monocular priors on the surface reconstruction benchmarks, and with them on \mipnerf, where we list it with GeoSVR.
On \scannetpp, we run every method ourselves.
The supplementary details each baseline.

\paragraph{Implementation Details}
We train each scene for 30k iterations on one NVIDIA RTX 4080 SUPER with the settings of GGGS.
We start the multi-view loss at iteration 7k.
We keep $K=8$ neighbors per reference view, with the pose ranking of PGSR until densification ends at iteration 15k and our selection with $\theta_{\mathrm{sat}}=10^\circ$ afterwards.
The bilateral window has $\ell=11$ samples per side at one-pixel spacing until 15k and $\ell=7$ at half-pixel spacing, covering $3.5\times3.5$ pixels, afterwards, with $\sigma_{\mathrm{c}}=0.015$ and $\sigma_{\mathrm{s}}=5$\,px.
We extract meshes by TSDF fusion~\cite{curless1996volumetric} on \dtu and \scannetpp and by marching tetrahedra~\cite{yu2024gaussian,zhang2026geometrygrounded} on \tnt.
We report the mean of three seeds, whose means differ by at most 0.002\,mm on \dtu, 0.002 on \tnt, and 0.016 on \scannetpp.

\begin{table*}[t]
  \centering
  \setlength{\tabcolsep}{3.8pt}  %
  \input{tables/scannetpp}
  \caption{\textbf{Surface reconstruction on \scannetpp.}
  F-score at 5\,cm ($\uparrow$) and training and meshing time per scene, with the \colorbox{firstcolor}{\textbf{first}}, \colorbox{secondcolor}{\underline{second}}, and \colorbox{thirdcolor}{third} best results.}
  \label{tab:scannetpp}
\end{table*}

\begin{table}[t]
  \centering
  \resizebox{\linewidth}{!}{\input{tables/mip}}
  \caption{\textbf{Novel view synthesis on \mipnerf.}
  We rank the first two groups separately, the novel view synthesis methods as \colorbox{firstnvscolor}{\textbf{first}}, \colorbox{secondnvscolor}{\underline{second}}, and \colorbox{thirdnvscolor}{third}, and the surface reconstruction methods as \colorbox{firstcolor}{\textbf{first}}, \colorbox{secondcolor}{\underline{second}}, and \colorbox{thirdcolor}{third}.}
  \label{tab:mip}
\end{table}

\begin{table}[t]
  \centering
  \setlength{\tabcolsep}{5pt}
  \begin{tabular}{lcc}
    \toprule
    & \scannetpp & \tnt \\
    Neighbors & F$\uparrow$ & F$\uparrow$ \\
    \midrule
    GGGS~\cite{zhang2026geometrygrounded} & 0.710 & 0.60 \\
    Pose ranking & 0.778 & 0.612 \\
    SfM points & 0.777 & 0.626 \\
    Top 8 by $Q$ & \textbf{0.783} & 0.633 \\
    Ours (greedy) & 0.780 & \textbf{0.642} \\
    \bottomrule
  \end{tabular}
  \caption{\textbf{Ablation of the neighbor selection.} Mean over the six scenes of each dataset and three seeds.
  GGGS, as in \cref{tab:tnt,tab:scannetpp}, keeps the pose ranking and the narrow, unweighted window throughout.
  The other rows use our bilateral window.
  The last two rows re-rank when densification ends.}
  \label{tab:ablation-tnt}
\end{table}

\begin{figure*}[t]
  \centering
  {\fontsize{8pt}{9.6pt}\selectfont\def\svgwidth{0.92\textwidth}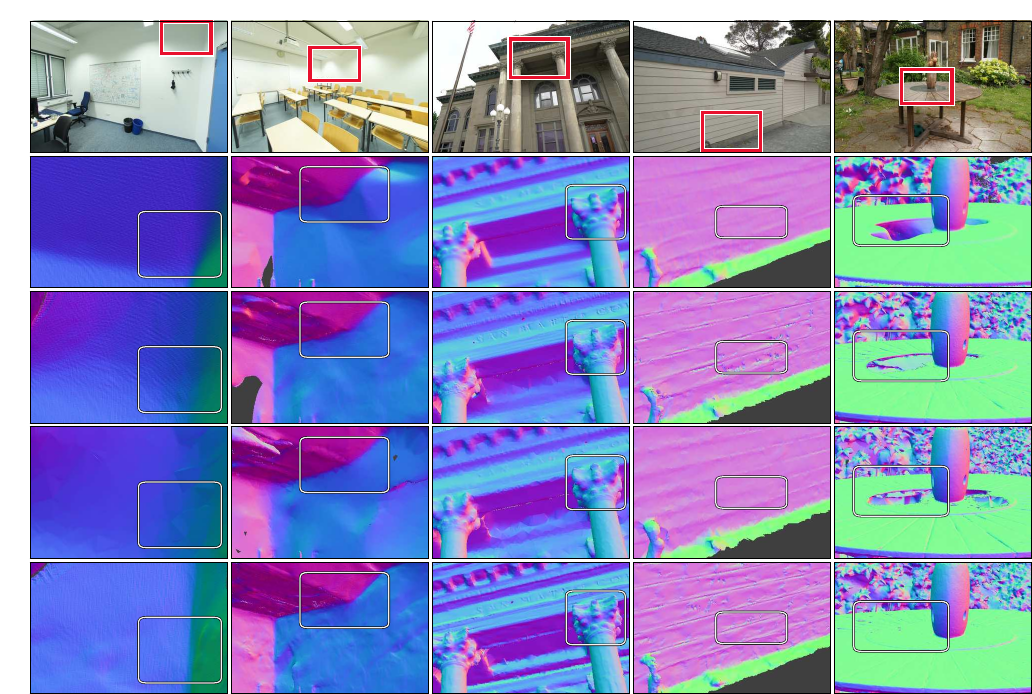}
  \caption{\textbf{Qualitative results.}
  Mesh normals in the regions boxed in the top row.
  On the textureless walls and ceilings of \scannetpp, our meshes stay flat where the baselines bulge or ripple.
  On \tnt, they keep the Courthouse capital and the Barn boards.}
  \label{fig:qualitative}
\end{figure*}

\subsection{Comparison}
\label{subsec:surf-recon}
As \cref{tab:dtu,tab:tnt,tab:scannetpp} and \cref{fig:qualitative} show, we reconstruct the best surfaces on all three datasets among the compared methods without monocular priors.
On \tnt, we also outperform GeoSVR, which uses a monocular depth prior.
On \dtu, we match the number it reports.
Our margin over GGGS on \dtu is small, as a robot arm moves the camera around textured objects~\cite{jensen2014large} and the closest views already triangulate well.
\tnt films large scenes along handheld paths, where the closest views give little parallax.
Wider-baseline neighbors give a clear gain there, as \cref{tab:ablation-tnt} shows.
On the textureless rooms of \scannetpp, the wide window lets us improve on GGGS in every scene.
GeoSVR, with its monocular depth prior, scores higher.
As \cref{tab:scannetpp} shows, we train on \scannetpp, neighbor selection included, in the time of GGGS and in half that of PGSR, with every method timed on the same RTX 4080 SUPER.
The selection takes under 3\,min per scene, except on Courthouse, whose cameras are so dense that the pose test admits about three times as many candidates per view as on Barn, so it takes 16\,min, with details in the supplementary.

\paragraph{Novel View Synthesis}
\label{subsec:nvs}
As \cref{tab:mip} shows, our loss constrains the geometry at little cost in rendering quality.
We render slightly below GGGS and on par with 3DGS and Mip-Splatting, which do not regularize the geometry.
We reach a higher \acs{psnr} than PGSR.
RayGaussX, built for rendering only, stays ahead.
With Spherical Voronoi color~\cite{disario2026spherical}, we render better indoors, as the supplementary shows.

\subsection{Ablation}
\label{subsec:ablation}
We ablate the neighbor selection and the \ac{ncc} window separately.
GGGS, row 1 of \cref{tab:ablation-tnt}, keeps the pose ranking and the narrow, unweighted window, and thus uses neither of our contributions.
Row 2 replaces its window with ours, and row 2 of \cref{tab:ablation-window} replaces its neighbors with ours.
On the textureless rooms of \scannetpp, the window brings most of the gain, and on the handheld paths of \tnt, the selection brings more of it than the window.
Row 3 scores the candidates on the shared \ac{sfm} points, as in the view selection of MVSNet~\cite{yao2018mvsnet}.
On \tnt, this direct transfer of \ac{mvs} view selection improves on the pose ranking.
Row 4 keeps the eight candidates with the highest $Q$ at 15k and raises the F-score further.
Our coverage selection in row 5 gives the highest F-score.
Rows 4 and 5 differ from row 2 only in the neighbors after 15k, so their gains on \tnt show that the rendered depth is accurate enough by then to choose them.
On \scannetpp, rows 2 to 5 lie within the seed spread, so we keep the coverage selection, with a single set of parameters for every dataset.

\begin{table}[t]
  \centering
  \begin{tabular}{ll@{\hspace{1.5em}}cc}
    \toprule
    \multicolumn{2}{c}{\ac{ncc} window} & \multicolumn{2}{c}{F-score$\uparrow$} \\
    \cmidrule(r){1-2} \cmidrule(l){3-4}
    7k--15k & 15k--30k & \scannetpp & \tnt \\
    \midrule
    \multicolumn{2}{l}{GGGS~\cite{zhang2026geometrygrounded}} & 0.710 & 0.60 \\
    $4{\times}4$ & $4{\times}4$ & 0.751 & 0.624 \\
    $11{\times}11$ & $4{\times}4$ & 0.770 & 0.619 \\
    $11{\times}11$ bil. & $11{\times}11$ bil. & \textbf{0.786} & 0.618 \\
    $11{\times}11$ bil. & $4{\times}4$ & 0.782 & 0.634 \\
    $11{\times}11$ bil. & $4{\times}4$ bil. & 0.780 & \textbf{0.642} \\
    \bottomrule
  \end{tabular}
  \caption{\textbf{Ablation of the \ac{ncc} window.} Mean over the six scenes of each dataset and three seeds.
  Our full method is last.
  GGGS, as in \cref{tab:tnt,tab:scannetpp}, keeps the pose ranking and the narrow, unweighted window throughout.
  The other rows use our neighbor selection.
  Window sizes in pixels, rounded.
  bil.: bilateral weights.}
  \label{tab:ablation-window}
\end{table}

In \cref{tab:ablation-window}, row 2 uses our selection with the narrow, unweighted window of GGGS throughout training.
Row 3 widens it to $11\times11$ until 15k, which raises the F-score on \scannetpp but not on \tnt.
Our full method, in the last row, adds the bilateral weights, which gain 0.023 on \tnt and less than the seed spread on \scannetpp.
Row 5 keeps the weights only before 15k and loses on \tnt, so the weights also help the narrow window.
Row 4 keeps the wide bilateral window to the end.
It scores highest on \scannetpp, 0.006 above our full method and within the seed spread, but on \tnt it falls below even row 2.
Narrowing at 15k gains as much on \tnt as the weights and costs little on \scannetpp, the best compromise between the two datasets.

\begin{table}[t]
  \centering
  \centering
  \begin{tabular}{lccc}
    \toprule
    Method & Prec.$\uparrow$ & Rec.$\uparrow$ & F-score$\uparrow$ \\
    \midrule
    Ours & 0.786 & 0.774 & 0.780 \\
    GeoSVR~\cite{li2025geosvr} & 0.802 & 0.807 & 0.804 \\
    GeoSVR + our loss & \textbf{0.816} & \textbf{0.829} & \textbf{0.822} \\
    \bottomrule
  \end{tabular}
  \caption{\textbf{Our multi-view loss on GeoSVR.}
  Mean over the six \scannetpp scenes and three seeds.}
  \label{tab:ablation-geosvr}
\end{table}

Our loss applies to any method that renders depth and normals, so we add it to GeoSVR, replacing its neighbor selection and \ac{ncc} term.
On \scannetpp, it raises GeoSVR's precision, recall, and F-score, most of all the recall (\cref{tab:ablation-geosvr}).

Our design choices hold beyond the settings of the tables.
Selecting once does not lock in the errors of the depth at 15k.
A second selection at 22k barely changes the F-score, and neighbors chosen on the final model cover little more of the image.
Nor do the results hinge on the exact parameters.
The selection scores alike for saturation angles from $5^\circ$ to $20^\circ$, and a $15\times15$ window gains less than the seed spread on \scannetpp.
Added to RaDe-GS, our loss and schedule raise its F-score to 0.778 on \scannetpp and 0.56 on \tnt.
The supplementary details these experiments, the choice of $\sigma_{\mathrm{c}}$, and the scoring on \ac{sfm} points of row 3 in \cref{tab:ablation-tnt}.

%% file: tables/scannetpp.tex
\begin{tabular}{lcccccccc}
\toprule
Method & 5a269ba6fe & 08bbbdcc3d & 39f36da05b & dc263dfbf0 & ef18cf0708 & fb564c935d & Mean & Time \\
\midrule
\multicolumn{9}{l}{\textit{Explicit}} \\
PGSR~\cite{chen2025pgsr} & 0.713 & \third{0.773} & 0.647 & \third{0.789} & 0.462 & 0.726 & 0.685 & 33.4\,m \\
RaDe-GS~\cite{zhang2026radegs} & \second{0.757} & \second{0.785} & \third{0.689} & \second{0.801} & \third{0.648} & \second{0.778} & \second{0.743} & 11.9\,m \\
CoMe~\cite{radl2026confidencebased} & 0.689 & 0.756 & 0.670 & 0.744 & 0.561 & 0.691 & 0.685 & 30.3\,m \\
GGGS~\cite{zhang2026geometrygrounded} & 0.719 & 0.752 & 0.664 & 0.777 & \second{0.650} & 0.696 & \third{0.710} & 16.2\,m \\
Gaussian Wrapping~\cite{gomez2026blobs} & \third{0.725} & 0.722 & \second{0.693} & 0.755 & 0.593 & \third{0.745} & 0.705 & 22.7\,m \\
MeshSplatting~\cite{held2026meshsplatting} & 0.628 & 0.688 & 0.621 & 0.663 & 0.466 & 0.686 & 0.625 & 23.4\,m \\
\cmidrule{1-9}
\textbf{Ours} & \first{0.784} & \first{0.828} & \first{0.724} & \first{0.843} & \first{0.699} & \first{0.799} & \first{0.780} & 16.8\,m \\
\midrule
\multicolumn{9}{l}{\textit{Depth prior}} \\
GeoSVR~\cite{li2025geosvr} & 0.848 & 0.787 & 0.776 & 0.758 & 0.817 & 0.837 & 0.804 & 47.1\,m \\
\bottomrule
\end{tabular}

%% file: tables/mip.tex
\begin{tabular}{lcccccc}
\toprule
 & \multicolumn{3}{c}{Indoor} & \multicolumn{3}{c}{Outdoor} \\
\cmidrule(lr){2-4} \cmidrule(lr){5-7}
Method & PSNR$\uparrow$ & SSIM$\uparrow$ & LPIPS$\downarrow$ & PSNR$\uparrow$ & SSIM$\uparrow$ & LPIPS$\downarrow$ \\
\midrule
\multicolumn{7}{l}{\textit{Novel view synthesis}} \\
3DGS~\cite{kerbl20233d} & \secondnvs{30.96} & \secondnvs{0.924} & \secondnvs{0.187} & \secondnvs{24.67} & \thirdnvs{0.728} & \secondnvs{0.240} \\
Mip-Splatting~\cite{yu2024mipsplatting} & \thirdnvs{30.90} & \thirdnvs{0.921} & \thirdnvs{0.194} & \thirdnvs{24.65} & \secondnvs{0.729} & \thirdnvs{0.245} \\
RayGaussX~\cite{blanc2025raygaussx} & \firstnvs{32.43} & \firstnvs{0.943} & \firstnvs{0.146} & \firstnvs{25.24} & \firstnvs{0.761} & \firstnvs{0.167} \\
\midrule
\multicolumn{7}{l}{\textit{Surface reconstruction}} \\
PGSR~\cite{chen2025pgsr} & 30.36 & \first{0.934} & \first{0.147} & 24.76 & 0.752 & 0.203 \\
RaDe-GS~\cite{zhang2026radegs} & \third{30.74} & 0.928 & 0.165 & \first{25.17} & \first{0.764} & \second{0.199} \\
GGGS~\cite{zhang2026geometrygrounded} & \first{31.02} & \first{0.934} & \second{0.154} & \second{25.09} & \third{0.760} & \first{0.196} \\
Gaussian Wrapping~\cite{gomez2026blobs} & 30.53 & \third{0.930} & 0.162 & 25.02 & \second{0.761} & 0.207 \\
\cmidrule{1-7}
\textbf{Ours} & \second{30.85} & \second{0.932} & \third{0.155} & \third{25.03} & 0.757 & \third{0.201} \\
\midrule
\multicolumn{7}{l}{\textit{Depth prior}} \\
GeoSVR~\cite{li2025geosvr} & 30.46 & 0.921 & 0.172 & 24.83 & 0.738 & 0.218 \\
MeshSplatting~\cite{held2026meshsplatting} & 27.56 & 0.863 & 0.267 & 22.45 & 0.620 & 0.346 \\
\bottomrule
\end{tabular}

%% file: figures/qualitative.pdf_tex
\begingroup%
  \makeatletter%
  \providecommand\color[2][]{%
    \errmessage{(Inkscape) Color is used for the text in Inkscape, but the package 'color.sty' is not loaded}%
    \renewcommand\color[2][]{}%
  }%
  \providecommand\transparent[1]{%
    \errmessage{(Inkscape) Transparency is used (non-zero) for the text in Inkscape, but the package 'transparent.sty' is not loaded}%
    \renewcommand\transparent[1]{}%
  }%
  \providecommand\rotatebox[2]{#2}%
  \newcommand*\fsize{\dimexpr\f@size pt\relax}%
  \newcommand*\lineheight[1]{\fontsize{\fsize}{#1\fsize}\selectfont}%
  \ifx\svgwidth\undefined%
    \setlength{\unitlength}{495bp}%
    \ifx\svgscale\undefined%
      \relax%
    \else%
      \setlength{\unitlength}{\unitlength * \real{\svgscale}}%
    \fi%
  \else%
    \setlength{\unitlength}{\svgwidth}%
  \fi%
  \global\let\svgwidth\undefined%
  \global\let\svgscale\undefined%
  \makeatother%
  \begin{picture}(1,0.67248486)%
    \lineheight{1}%
    \setlength\tabcolsep{0pt}%
    \put(0,0){\includegraphics[width=\unitlength,page=1]{figures/qualitative.pdf}}%
    \put(0.12472728,0.65700253){\makebox(0,0)[t]{\lineheight{1.25}\smash{\begin{tabular}[t]{c}\scannetpp 39f36da05b\end{tabular}}}}%
    \put(0.0262303,0.56847602){\rotatebox{90}{\makebox(0,0)[lt]{\lineheight{1.25}\smash{\begin{tabular}[t]{l}Image\end{tabular}}}}}%
    \put(0.0262303,0.43705935){\rotatebox{90}{\makebox(0,0)[lt]{\lineheight{1.25}\smash{\begin{tabular}[t]{l}PGSR\end{tabular}}}}}%
    \put(0.0262303,0.3041288){\rotatebox{90}{\makebox(0,0)[lt]{\lineheight{1.25}\smash{\begin{tabular}[t]{l}GGGS\end{tabular}}}}}%
    \put(0.0262303,0.15344445){\rotatebox{90}{\makebox(0,0)[lt]{\lineheight{1.25}\smash{\begin{tabular}[t]{l}G. Wrapping\end{tabular}}}}}%
    \put(0.0262303,0.04805557){\rotatebox{90}{\makebox(0,0)[lt]{\lineheight{1.25}\smash{\begin{tabular}[t]{l}Ours\end{tabular}}}}}%
    \put(0.31963637,0.65708284){\makebox(0,0)[t]{\lineheight{1.25}\smash{\begin{tabular}[t]{c}\scannetpp 08bbbdcc3d\end{tabular}}}}%
    \put(0.51454545,0.65708284){\makebox(0,0)[t]{\lineheight{1.25}\smash{\begin{tabular}[t]{c}Courthouse (\tnt)\end{tabular}}}}%
    \put(0.70945453,0.65708284){\makebox(0,0)[t]{\lineheight{1.25}\smash{\begin{tabular}[t]{c}Barn (\tnt)\end{tabular}}}}%
    \put(0.90436364,0.65708284){\makebox(0,0)[t]{\lineheight{1.25}\smash{\begin{tabular}[t]{c}Garden (\mipnerf)\end{tabular}}}}%
  \end{picture}%
\endgroup%

%% file: sec/5_conclusion.tex
\section{Conclusion}
\label{sec:conclusion}
We have presented a multi-view loss for \ac{3dgs} surface reconstruction that selects the neighbor views by their triangulation angle on the rendered depth, weights the pixels of each patch bilaterally, and narrows the window once the geometry has formed.
Among the compared methods without monocular priors, we reconstruct the most accurate surfaces on object, outdoor, and indoor scenes, in about the training time of GGGS on most scenes.
We obtain these results with a single set of parameters on every dataset, without tuning per scene.
Our ablations suggest that, once densification ends, the rendered depth is accurate enough to choose the neighbor views that constrain it.
On textureless rooms, GeoSVR, which uses a monocular depth prior, still reconstructs more accurate surfaces, and our loss makes them more accurate as well.
Learning $\sigma_{\mathrm{c}}$, the window size, and the switch to the narrow window per scene, without manual tuning, is a natural next step.

%% file: sec/X_suppl.tex
\maketitlesupplementary

\section{Photometric and Depth-Normal Losses}
\label{sec:suppl-losses}
To compare the rendered image $\hat{\mathbf{C}}$ with the input image $\mathbf{C}$, we combine an $L_1$ and an \acs{ssim} loss in $\mathcal{L}_{\mathrm{c}}$.
As in PGSR~\cite{chen2025pgsr}, we correct the exposure of each rendered image with per-image parameters $a,b$, which absorb the lighting changes between the input images:
\begin{equation}
  \mathcal{L}_{\mathrm{c}}=(1-\lambda_{\mathrm{ssim}})\,\big\lVert e^{a}\hat{\mathbf{C}}+b-\mathbf{C}\big\rVert_1
  +\lambda_{\mathrm{ssim}}\,\big(1-\mathrm{SSIM}(\hat{\mathbf{C}},\mathbf{C})\big).
\end{equation}

To align the rendered normals with the shape of the depth map, we penalize the cosine distance between the two in $\mathcal{L}_{\mathrm{dn}}$:
\begin{equation}
  \mathcal{L}_{\mathrm{dn}}=\frac{1}{|\mathcal{U}|}\sum_{\mathbf{u}\in\mathcal{U}}
  \big(1-\hat{\mathbf{N}}(\mathbf{u})^\top\tilde{\mathbf{N}}(\mathbf{u})\big),
\end{equation}
where $\mathcal{U}$ is the set of pixels with a depth, $\hat{\mathbf{N}}$ is the rendered normal map of \cref{subsec:mv-loss} of the main paper, and $\tilde{\mathbf{N}}$ is the normal map that we compute by finite differences from the depth map $D$ of \cref{subsec:depth-rast}.

\section{Implementation Details}
\label{sec:suppl-impl}
Apart from the neighbor selection and the \ac{ncc} window, we keep the official settings of GGGS~\cite{zhang2026geometrygrounded}, including its learning rates of 0.0013 and 0.00011 for the base color and the higher degrees of the spherical harmonics.
We train with Adam~\cite{kingma2015adam}, with $\lambda_{\mathrm{ssim}}=0.2$, $\lambda_{\mathrm{dn}}=0.05$, $\lambda_{\mathrm{pc}}=0.6$, and $\lambda_{\mathrm{gc}}=0.02$.
We start the depth-normal loss at iteration 7k, together with the multi-view loss.
We use the per-image exposure correction of $\mathcal{L}_{\mathrm{c}}$ on the three surface reconstruction benchmarks, but not on \mipnerf, since the test views of novel view synthesis have no exposure parameters.
We report the mean of three seeds, whose means differ by at most 0.002\,mm on \dtu, 0.002 on \tnt, 0.016 on \scannetpp, and 0.05\,dB in \acs{psnr}, 0.0005 in \acs{ssim}, and 0.0006 in \acs{lpips} on \mipnerf.

We keep the pose test of PGSR~\cite{chen2025pgsr} with its default values on all datasets, $\beta_{\max}=30^\circ$, $\delta_{\min}=0.01$, and $\delta_{\max}=1.5$ in scene units.
As the triangulation score rewards wide angles, the angle limit also bounds the baseline of the selected neighbors, and keeps the selection from reaching oblique views, where the homography warp degrades.
In the coverage selection, ties go to the candidate that comes first in the pose ranking.
We run the neighbor selection and switch to the narrow \ac{ncc} window when densification ends, at iteration 15k.
As in PGSR, we drop the patches with $1-\mathrm{NCC}^2\ge0.9$ from $\mathcal{L}_{\mathrm{pc}}$.
To add our loss to GeoSVR~\cite{li2025geosvr}, we replace its neighbor selection and \ac{ncc} term with ours, keep its geometric term and monocular depth prior, and scale our schedule to its 20k iterations.

On \dtu, we fuse the rendered depth maps into a mesh with a voxel of 2\,mm and a maximum depth of 8, and keep its largest connected component, as in 2DGS~\cite{huang20242d}.
We do not cull the mesh with the object masks.
To score a mesh, we align it to the ground truth with the similarity that maps our camera centers to those of \dtu, and run the official evaluation, which keeps only the points inside the observation mask of each scan.

\section{Baselines}
\label{sec:suppl-baselines}
On \dtu, \tnt, and \mipnerf, we take the numbers of the baselines from their papers, with two exceptions.
We run MeshSplatting~\cite{held2026meshsplatting} ourselves on all datasets.
We also run Gaussian Wrapping~\cite{gomez2026blobs} on \mipnerf, and report the mean of three seeds at the image resolution of our method.
On \dtu, RaDe-GS~\cite{zhang2026radegs} and GGGS~\cite{zhang2026geometrygrounded} extract and evaluate their meshes exactly as we do (\cref{sec:suppl-impl}).
PGSR~\cite{chen2025pgsr} also keeps the largest connected component without culling the mesh with the object masks, but fuses the depth only up to 5 instead of 8 and uses its own evaluation script.
CoMe~\cite{radl2026confidencebased} keeps the whole fused mesh and culls it with dilated object masks before its own evaluation.
Gaussian Wrapping has not released its protocol for \dtu.
On \tnt, GGGS meshes the scene with marching tetrahedra, as we do.

On \scannetpp, we run the official code of every method on the six scenes of CoMe~\cite{radl2026confidencebased}, and report the mean of seeds 0, 42, and 1, with the default seed of GeoSVR in place of 0.
All methods train at half resolution on the same DSLR images and hold out the test frames.
We score them with the same F-score at 5\,cm against the laser scan.
As only CoMe~\cite{radl2026confidencebased} and GeoSVR~\cite{li2025geosvr} have settings for indoor scenes, we train PGSR~\cite{chen2025pgsr}, RaDe-GS~\cite{zhang2026radegs}, GGGS~\cite{zhang2026geometrygrounded}, and Gaussian Wrapping~\cite{gomez2026blobs} with the settings their authors use on \tnt, and CoMe and GeoSVR with their settings for \scannetpp.
We extract the mesh of each method with its own extraction.
PGSR and RaDe-GS fuse the depth into a TSDF~\cite{curless1996volumetric} limited to the bounding box of the scan, with a voxel of 1/2048 of its largest side, as we do.
GGGS and GeoSVR also fuse their depth into a TSDF, with their own settings.
CoMe extracts its mesh with marching tetrahedra, and Gaussian Wrapping with its own pivot-based extraction.
MeshSplatting outputs a mesh directly.

Our numbers on \scannetpp are higher than those that CoMe~\cite{radl2026confidencebased} reports on the same six scenes, for CoMe and the baselines it shares with us, because we align the initialization with the cameras.
The \ac{sfm} points that come with \scannetpp lie in a different frame from the camera poses, which differs by a swap of the $x$ and $y$ axes and a sign flip of $z$.
The \scannetpp reader of CoMe uses the points unchanged, so the initial Gaussians are misaligned with the views.
We map the points into the frame of the cameras for every method.

We report MeshSplatting without its monocular normal and depth priors on the three surface reconstruction benchmarks, so that it competes on equal terms with the other ranked methods, none of which uses a prior.
In our runs, the depth prior raises its scores only on \scannetpp.
On \mipnerf, we follow the protocol of its authors, with both priors.
On \scannetpp, we train it with its default hyperparameters, which give a higher F-score without priors than its preset for indoor scenes.
We time it on the same GPU as our method.

\section{Neighbor Selection on \acs*{sfm} Points}
\label{sec:suppl-sfm}
For row 3 of \cref{tab:ablation-tnt} of the main paper, we score the candidates on the sparse \ac{sfm} points instead of the rendered depth.
Let $\mathcal{P}_r$ be the set of \ac{sfm} points that view $r$ observes, taken from the whole reconstruction without filtering.
The reference view $r$ and a candidate $n$ share the points in $\mathcal{P}_r\cap\mathcal{P}_n$, and see each such point $\mathbf{p}$ under the triangulation angle
\begin{equation}
  \theta_n(\mathbf{p})=\angle\big(\mathbf{o}_r-\mathbf{p},\
  \mathbf{o}_n-\mathbf{p}\big).
\end{equation}
As in the view selection of MVSNet~\cite{yao2018mvsnet}, we weight each angle with a Gaussian centered at $\theta_0$, here with a single width $\sigma_\theta$, and drop the angles below $\theta_{\min}$:
\begin{equation}
  w(\theta)=\begin{cases}
    \exp\!\Big(-\dfrac{(\theta-\theta_0)^2}{2\sigma_\theta^2}\Big),
      & \theta\ge\theta_{\min},\\
    0, & \text{otherwise},
  \end{cases}
\end{equation}
with $\theta_0=5^\circ$, $\sigma_\theta=10^\circ$, and $\theta_{\min}=1^\circ$.
We score candidate $n$ by the weighted fraction of the reference points that it triangulates:
\begin{equation}
  S(r,n)=\frac{1}{|\mathcal{P}_r|}
  \sum_{\mathbf{p}\in\mathcal{P}_r\cap\mathcal{P}_n}w\big(\theta_n(\mathbf{p})\big).
\end{equation}
As in our selection, we restrict the candidates to $\mathcal{C}(r)$ with the pose test of \cref{eq:pose-test} of the main paper.
We rank them by $S$, break ties by the distance $d_{rn}$, and keep the first $K=8$.
We drop the candidates with $S=0$, so a view can keep fewer than $K$ neighbors.
On \tnt, a view keeps 7.6 to 8 neighbors on average, depending on the scene.
We run this selection once, when we load the scene, and use its neighbors from iteration 7k to 30k, without the re-ranking at 15k.

\section{Coverage of the Selected Neighbors}
\label{sec:suppl-coverage}
We run the coverage selection once, when densification ends, because the rendered depth is by then accurate enough for wide-baseline candidates.
We score a candidate only on $\mathcal{U}_{\mathrm{p}}(r,n)$, whose pixels pass the forward-backward test $\phi<1$\,px at iteration 15k.
A candidate at a wide angle turns a depth error into a larger pixel shift than an adjacent frame does.
A depth that is still wrong at 15k would thus exclude the wide-baseline candidates and leave the selection with the adjacent frames.
To test this, \cref{tab:suppl-coverage} reports, at iteration 15k on \scannetpp and \tnt, the fraction of reference pixels that lie in $\mathcal{U}_{\mathrm{p}}(r,n)$ for at least one selected neighbor, for the pose ranking of PGSR and for our selection.
It also reports how much more $\sin^2\theta$ our selection gathers than the pose ranking, summed over these pixels and over the eight neighbors.
On \scannetpp, this fraction is 67 to 76\% with our neighbors, at most 2 percentage points below the pose ranking, at 1.5 to 3.9 times the summed $\sin^2\theta$.
On \tnt, it is 72 to 89\%, 2 to 6 percentage points below the pose ranking, at 2.4 to 8.7 times the summed $\sin^2\theta$.
The wide-baseline views thus pass the test on nearly as many pixels as the adjacent frames, so the depth is accurate enough once densification ends.

Selecting once does not lock in the errors of the depth at 15k, although a pixel outside every $\mathcal{U}_{\mathrm{p}}(r,n)$ does not count in the selection.
To test this, we run the selection again on the final model of each \tnt scene, and again at iteration 22k during training.
The neighbors selected at 15k and at 30k largely agree.
Of the reference views, 89\% keep their first neighbor, and 58\% keep all eight.
Courthouse changes the most, since its many candidates leave many near ties in the greedy selection, but 81\% of its views still keep their first neighbor.
At 15k, 19\% of the pixels of a reference view lie outside $\mathcal{U}_{\mathrm{p}}(r,n)$ for all its neighbors.
At 30k, the same neighbors accept 20.3\% of these pixels, and the neighbors selected on the final model accept 21.3\%.
A selection on the final model would thus recover only 0.2\% of the image, so the pixels left out at 15k are not left out because of the neighbors chosen then.
A second selection at 22k raises the F-score on \tnt by only 0.002 on average, and on only 9 of the 18 scene-seed pairs.

\begin{table}[t]
  \centering
  \begin{tabular}{lccc}
    \toprule
    Scene & Pose ranking & Ours & Score ratio \\
    \midrule
    08bbbdcc3d & 0.678 & 0.667 & 1.5 \\
    39f36da05b & 0.760 & 0.745 & 3.9 \\
    5a269ba6fe & 0.768 & 0.758 & 2.3 \\
    dc263dfbf0 & 0.708 & 0.691 & 1.8 \\
    ef18cf0708 & 0.717 & 0.704 & 2.6 \\
    fb564c935d & 0.775 & 0.753 & 2.8 \\
    \midrule
    Mean & 0.734 & 0.720 & 2.5 \\
    \midrule
    Ignatius & 0.853 & 0.828 & 2.9 \\
    Truck & 0.909 & 0.887 & 3.3 \\
    Barn & 0.807 & 0.787 & 2.7 \\
    Caterpillar & 0.855 & 0.808 & 3.0 \\
    Meetingroom & 0.863 & 0.824 & 2.4 \\
    Courthouse & 0.773 & 0.718 & 8.7 \\
    \midrule
    Mean & 0.843 & 0.809 & 3.8 \\
    \bottomrule
  \end{tabular}
  \caption{\textbf{Pixels accepted by the selected neighbors at 15k.}
  Fraction of reference pixels in $\mathcal{U}_{\mathrm{p}}(r,n)$ for at least one of the $K=8$ neighbors, averaged over the training views of each \scannetpp and \tnt scene.
  Score ratio: $\sin^2\theta$ summed over these pixels and the eight neighbors, for our selection over the pose ranking.}
  \label{tab:suppl-coverage}
\end{table}

\section{Cost of the Neighbor Selection}
\label{sec:suppl-cost}
The neighbor selection takes a small share of the training time on all scenes but Courthouse.
To select at iteration 15k, we render the depth of every training view once and score each of its candidates in $\mathcal{C}(r)$ with the \ac{ncc} over the whole image.
The cost of the selection thus grows with the number of scored pairs, at about 8\,ms each on top of a fixed overhead of under a minute.
\Cref{tab:suppl-cost} gives its wall-clock time and the time per iteration of each training stage, with each run alone on one RTX 4080 SUPER.
The selection takes 4.8\% of the training time on \scannetpp and 8.4\% on five of the six \tnt scenes.
The times of \cref{tab:scannetpp} of the main paper also include the mesh extraction, about 2.4\,min per scene.

Courthouse is an outlier, since its 1106 views cover about the same extent as the other \tnt scenes.
$\mathcal{C}(r)$ thus holds 107 candidates per view on average, against 16 to 34 on the other scenes, and the selection scores 118k pairs, 8.5 times as many as on Barn.
At the same cost per pair as on the other scenes, it takes 16\,min, 57\% of the training.
The gain on Courthouse justifies this time.
There, the re-ranking at 15k raises the F-score in each of the three seeds, on average by 0.060 over the pose ranking and by 0.034 over the \ac{sfm} points.
On the other five scenes, these gains average 0.024 and 0.012.
Keeping only the nearest candidates in $\mathcal{C}(r)$ would shorten the selection but drop the wide baselines it picks, since 55\% of the neighbors selected on Courthouse lie beyond the 32 nearest candidates.

\begin{table}[t]
  \centering
  \setlength{\tabcolsep}{3pt}
  \resizebox{\linewidth}{!}{%
  \begin{tabular}{lcccccc}
    \toprule
    & & & \multicolumn{3}{c}{ms per iteration} & \\
    \cmidrule(lr){4-6}
    Scenes & Views & Selection & 0--7k & 7k--15k & 15k--30k & Total \\
    \midrule
    \scannetpp & 149--345 & 23\,s--1.6\,m & 8.7 & 31.7 & 32.3 & 14.4\,m \\
    \tnt, 5 scenes & 251--410 & 1.4--2.9\,m & 13.2 & 48.3 & 51.9 & 23.3\,m \\
    Courthouse & 1106 & 16.4\,m & 8.1 & 26.1 & 29.6 & 28.7\,m \\
    \bottomrule
  \end{tabular}}
  \caption{\textbf{Training cost per stage.}
  Mean over three seeds, with each run alone on one RTX 4080 SUPER.
  Selection: wall-clock time of the neighbor selection at 15k in the runs of the main paper, range over the scenes.
  Total: whole training, selection included.
  \tnt, 5 scenes: all but Courthouse.}
  \label{tab:suppl-cost}
\end{table}

\section{Support of the Bilateral Window}
\label{sec:suppl-color}
We set $\sigma_{\mathrm{c}}$ to a few gray levels, so that the weights follow the texture.
COLMAP~\cite{schonberger2016pixelwise} uses $\sigma_{\mathrm{c}}=0.2$, a fifth of the intensity range.
A sample that differs from the center by 0.1 then keeps a color weight of 0.88, and the filter stays close to its spatial term.
With our $\sigma_{\mathrm{c}}$, the intensities of a textureless wall vary by much less than $\sigma_{\mathrm{c}}$ around the center, so the color term stays close to one and the window keeps the support of its spatial term.
On a textured or shaded surface, the samples whose color departs from the center lose their weight, and the support shrinks to the region around $\mathbf{u}$ that shares its color (\cref{fig:bilateral} of the main paper).

\begin{figure*}[t]
  \centering
  {\fontsize{8pt}{9.6pt}\selectfont\def\svgwidth{\textwidth}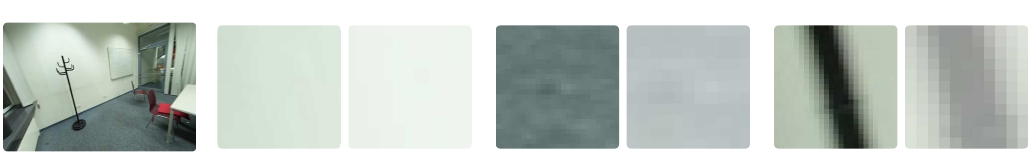}
  \caption{\textbf{Bilateral weights on \scannetpp.}
  We show the weights $\kappa_k$ of the $11\times11$ window (dashed) at a wall (a), a carpet (b), and a coat-stand pixel (c), with the effective fraction of samples they keep.
  On the wall, $\kappa_k$ keeps nearly the whole window, so the \ac{ncc} gathers the faint shading.
  On the coat stand, it keeps the pole and drops the wall behind it, which the plane of $\bH_{rn}$ does not fit.}
  \label{fig:suppl-kappa}
\end{figure*}

The wide window thus keeps nearly its whole support on uniform surfaces and a small one on texture (\cref{fig:suppl-kappa}).
To measure the support, we compute the effective number of samples $(\sum_k\kappa_k)^2/\sum_k\kappa_k^2$ of each window, as a fraction of its $\ell^2$ samples.
We sample 1.2 million pixels of the training images of each dataset, and split them by the intensity gradient at the center, below or above 0.01.
With the spatial term alone, a flat patch keeps 95\% of the samples of the wide window.
On the low-gradient pixels, the wide window keeps a median of 92\% of its samples on \scannetpp and 84\% on \tnt.
On the other pixels, it keeps 40\% and 28\%.

The weights barely change which patches the variance test of $\mathcal{L}_{\mathrm{pc}}$ removes, which are almost only nearly constant patches.
The small $\sigma_{\mathrm{c}}$ bounds the weighted variance of a patch, since a sample that differs from the center by $d$ contributes $\kappa_k d^2\le 2\sigma_{\mathrm{c}}^2/e$ to it.
Over the sampled pixels, the weighted variance per sample of the wide window has a median of $0.21\,\sigma_{\mathrm{c}}^2$ on \scannetpp and $0.52\,\sigma_{\mathrm{c}}^2$ on \tnt, and never exceeds $3.5\,\sigma_{\mathrm{c}}^2$.
The variance test keeps the patches whose weighted variance per sample exceeds $1.0\times10^{-7}$, the threshold of RaDe-GS~\cite{zhang2026radegs} and GGGS~\cite{zhang2026geometrygrounded} divided by their 49 samples.
As this threshold lies three orders of magnitude below $\sigma_{\mathrm{c}}^2$, the weights change the fraction of patches that pass it by at most 0.1 percentage points.
With the wide window, 98.8\% of the pixels pass on \scannetpp and 96.8\% on \tnt, and almost all the patches that fail span at most two gray levels, such as a white wall or the sky.

\section{Parameters of the Multi-View Loss}
\label{sec:suppl-params}
Our results do not rest on the chosen values of the parameters of the multi-view loss.
Every setting in \cref{tab:suppl-ncc,tab:suppl-selection} still outperforms the strongest baseline, RaDe-GS on \scannetpp and GGGS on \tnt.
To show this, we vary one parameter of our full method at a time, with three seeds per value.
On \scannetpp, we vary the color scale $\sigma_{\mathrm{c}}$ of the bilateral weights and the size of the window before iteration 15k, and keep the narrow window after 15k (\cref{tab:suppl-ncc}).
On \tnt, we vary the saturation angle $\theta_{\mathrm{sat}}$ of the coverage selection, and compare the greedy selection with the eight candidates of highest $Q$ (\cref{tab:suppl-selection}).
For each seed, the other \tnt runs of a scene resume from a checkpoint of our full method at 15k, so they differ from it only in the neighbors selected at 15k and in the training after it.
Over the three seeds, the F-score of our full method on \scannetpp differs by up to 0.016, which gives the scale of the variation between runs.

The value of $\sigma_{\mathrm{c}}$ we use gives the highest precision, recall, and F-score.
A narrower $\sigma_{\mathrm{c}}$ cuts the window on the faint intensity variations of a textureless wall, and a wider one approaches the spatial term alone (\cref{sec:suppl-color}).

Densification needs a window of about $11\times11$, and a wider one gives no consistent gain.
Shrinking the window during densification lowers both precision and recall.
The $15\times15$ window scores 0.006 higher in F-score than the $11\times11$ one, which is less than the spread between seeds, and it does not outperform the $11\times11$ window on one of the three seeds.

On \tnt, the selection does not depend on the exact choice of $\theta_{\mathrm{sat}}$, as long as the score saturates.
Without saturation, $\sin^2\theta$ gives the lowest F-score of the five settings.
A pixel then keeps gaining score from ever wider views, so the greedy step can prefer a wider view of pixels it already covers over a view of uncovered ones.
All saturation angles from $5^\circ$ to $20^\circ$ are on par.
The eight candidates of highest $Q$ give a lower F-score than the greedy selection on five of the six scenes.
These are the \tnt results of rows 4 and 5 of \cref{tab:ablation-tnt} of the main paper.

\begin{table}[t]
  \centering
  \begin{tabular}{lccc}
    \toprule
    & Prec.$\uparrow$ & Rec.$\uparrow$ & F-score$\uparrow$ \\
    \midrule
    \multicolumn{4}{l}{$\sigma_{\mathrm{c}}$} \\
    0.005 & 0.784 & 0.760 & 0.771 \\
    0.015 (ours) & \textbf{0.786} & \textbf{0.774} & \textbf{0.780} \\
    0.05 & 0.776 & 0.772 & 0.774 \\
    0.2 & 0.771 & 0.767 & 0.768 \\
    \midrule
    \multicolumn{4}{l}{Window, 7k--15k} \\
    $4{\times}4$ & 0.760 & 0.740 & 0.750 \\
    $7{\times}7$ & 0.777 & 0.760 & 0.768 \\
    $11{\times}11$ (ours) & 0.786 & 0.774 & 0.780 \\
    $15{\times}15$ & \textbf{0.791} & \textbf{0.781} & \textbf{0.786} \\
    \bottomrule
  \end{tabular}
  \caption{\textbf{Parameters of the bilateral \ac{ncc} window.}
  Mean over the six \scannetpp scenes and three seeds.
  Window sizes in pixels.
  All windows use bilateral weights and switch to $4\times4$ at 15k.}
  \label{tab:suppl-ncc}
\end{table}

\begin{table}[t]
  \centering
  \begin{tabular}{lccc}
    \toprule
    & Prec.$\uparrow$ & Rec.$\uparrow$ & F-score$\uparrow$ \\
    \midrule
    \multicolumn{4}{l}{$\theta_{\mathrm{sat}}$, greedy} \\
    none & 0.642 & 0.640 & 0.637 \\
    $5^\circ$ & \textbf{0.650} & 0.646 & 0.643 \\
    $10^\circ$ (ours) & 0.648 & 0.645 & 0.642 \\
    $15^\circ$ & \textbf{0.650} & \textbf{0.648} & \textbf{0.644} \\
    $20^\circ$ & 0.647 & 0.645 & 0.642 \\
    \midrule
    \multicolumn{4}{l}{Selection} \\
    Top 8 by $Q$ & 0.640 & 0.637 & 0.633 \\
    Ours (greedy) & \textbf{0.648} & \textbf{0.645} & \textbf{0.642} \\
    \bottomrule
  \end{tabular}
  \caption{\textbf{Parameters of the neighbor selection.}
  Mean over the six \tnt scenes and three seeds.
  For each seed, the other runs resume from our full method at 15k.
  None: $q_n=\sin^2\theta_n$ without saturation.}
  \label{tab:suppl-selection}
\end{table}

\begin{figure*}[t]
  \centering
  {\fontsize{8pt}{9.6pt}\selectfont\def\svgwidth{\textwidth}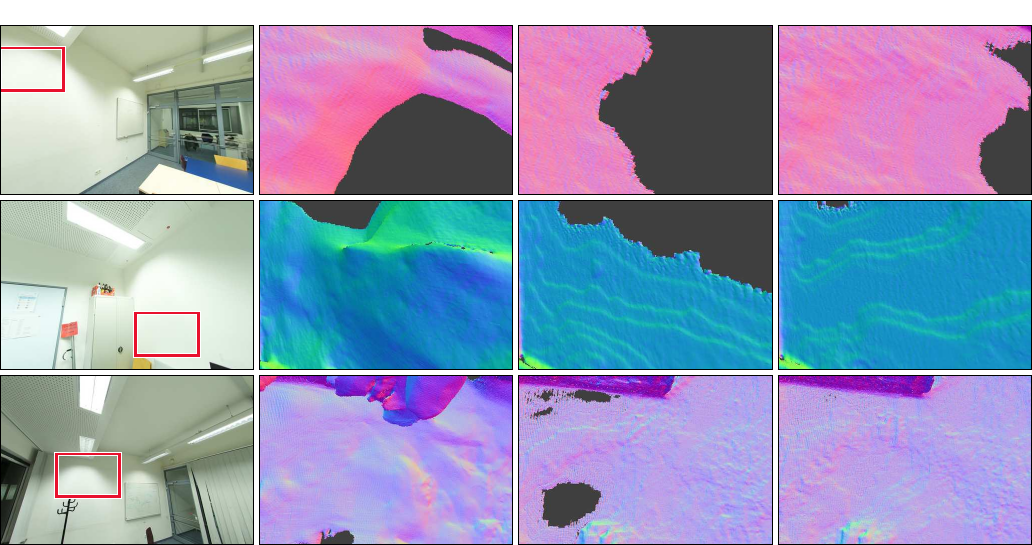}
  \caption{\textbf{Our loss on GeoSVR.}
  Mesh normals of textureless \scannetpp walls, in the regions boxed on the left.
  Our method and GeoSVR leave holes there, and GeoSVR with our loss fills most of them.}
  \label{fig:geosvr}
\end{figure*}

\section{Our Loss on Other Methods}
\label{sec:suppl-other-methods}
Our loss applies to any method that renders depth and normals, so we also add it to RaDe-GS~\cite{zhang2026radegs}, as we add it to GeoSVR in the main paper.
We train RaDe-GS with its rasterizer and our losses, neighbor selection, and schedule, and extract the meshes as for our method.
Our loss raises the F-score of RaDe-GS on both datasets (\cref{tab:suppl-rasterizer}).

The gain on \tnt does not come from the mesh extraction.
There, we mesh with the marching tetrahedra of GGGS, whereas RaDe-GS fuses its depth into a TSDF limited to a box around the evaluated region.
With this bounded fusion, RaDe-GS with our loss scores about the same on average, 0.566 against 0.562 for seed 0, still above the 0.52 of RaDe-GS.

\begin{table}[t]
  \centering
  \begin{tabular}{lcc}
    \toprule
    Method & \tnt & \scannetpp \\
    \midrule
    RaDe-GS~\cite{zhang2026radegs} & 0.52 & 0.743 \\
    RaDe-GS + our loss & \textbf{0.56} & \textbf{0.778} \\
    \bottomrule
  \end{tabular}
  \caption{\textbf{Our loss on RaDe-GS.}
  F-score, mean over the six scenes of each dataset.
  RaDe-GS as in \cref{tab:tnt,tab:scannetpp} of the main paper, and RaDe-GS with our loss over three seeds.}
  \label{tab:suppl-rasterizer}
\end{table}

\Cref{fig:geosvr} shows where our loss improves GeoSVR in \cref{tab:ablation-geosvr} of the main paper.
We pick crops where GeoSVR with our loss has a lower normal error than both GeoSVR and our method, so that the gain there comes from neither the voxel representation nor our loss alone.

\section{Spherical Voronoi Color}
\label{sec:suppl-voronoi}
Our loss also works with a different color formulation.
To show this, we replace the spherical harmonics of degree 3 that our method keeps from GGGS with Spherical Voronoi~\cite{disario2026spherical}, with eight sites per Gaussian and the learning rates of its release, and keep the rest of our full method (\cref{tab:suppl-voronoi}).
On the outdoor scenes of \mipnerf, we also stop the training at 20k iterations, as its authors recommend.

Spherical Voronoi renders better indoors, but trains longer, so we keep spherical harmonics.
It raises the \acs{psnr} by 1.3\,dB on the indoor \mipnerf scenes and by 0.10\,dB on the outdoor ones, where its \acs{ssim} and \acs{lpips} are worse.
With the same number of Gaussians, it trains 20 to 50\% longer.

\begin{table}[t]
  \centering
  \setlength{\tabcolsep}{4pt}
  \begin{tabular}{llcc}
    \toprule
    Scenes & Metric & SH (ours) & Sph.\ Voronoi \\
    \midrule
    Indoor & \acs{psnr}$\uparrow$ & 30.85 & \textbf{32.19} \\
    & \acs{ssim}$\uparrow$ & 0.932 & \textbf{0.937} \\
    & \acs{lpips}$\downarrow$ & 0.155 & \textbf{0.150} \\
    \midrule
    Outdoor & \acs{psnr}$\uparrow$ & 25.03 & \textbf{25.13} \\
    & \acs{ssim}$\uparrow$ & \textbf{0.757} & 0.753 \\
    & \acs{lpips}$\downarrow$ & \textbf{0.201} & 0.208 \\
    \bottomrule
  \end{tabular}
  \caption{\textbf{Spherical harmonics against Spherical Voronoi.}
  Results on \mipnerf with Spherical Voronoi~\cite{disario2026spherical} in place of spherical harmonics, and the rest of our full method unchanged.
  Means over seeds 0, 42, and 1.
  Spherical Voronoi trains for 30k iterations indoors and 20k outdoors.}
  \label{tab:suppl-voronoi}
\end{table}

\section{Qualitative Results}
\label{sec:suppl-qualitative}
\begin{figure*}[p]
  \centering
  {\fontsize{8pt}{9.6pt}\selectfont\def\svgwidth{\textwidth}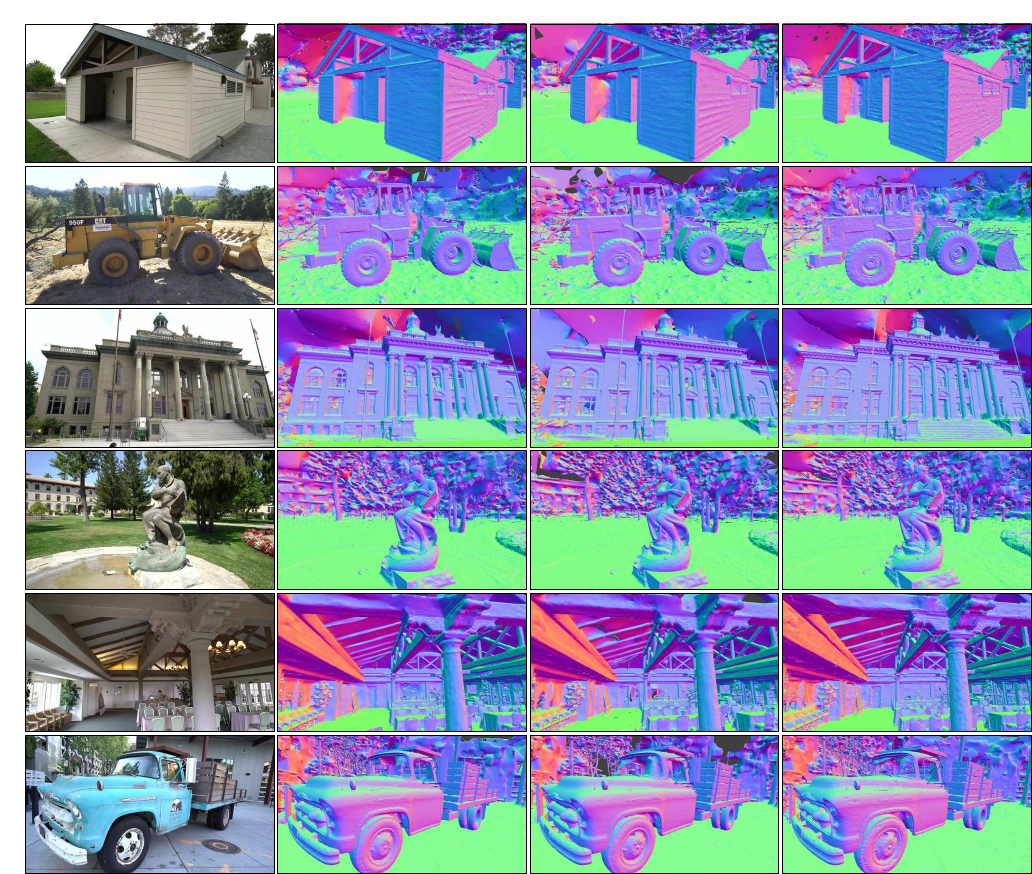}
  \caption{\textbf{Whole \tnt meshes.}
  Mesh normals of the full scenes, background included, from one wide training view each.
  All methods recover the main structures, and the trees and the sky in the background are noisy for all of them.}
  \label{fig:suppl-far}
\end{figure*}

\begin{figure*}[p]
  \centering
  {\fontsize{8pt}{9.6pt}\selectfont\def\svgwidth{\textwidth}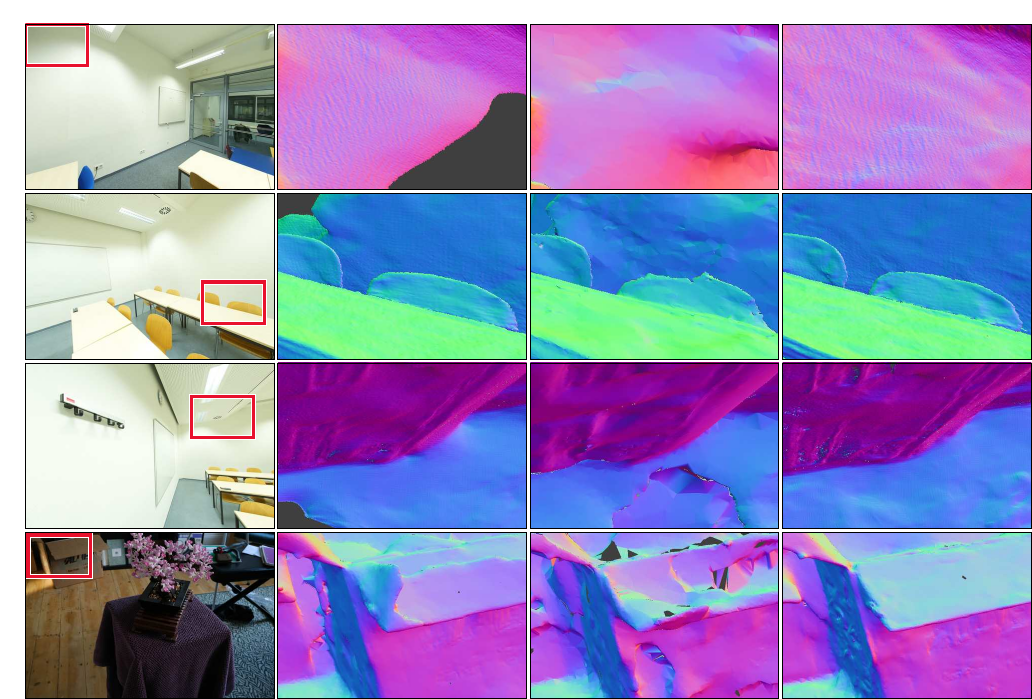}
  \caption{\textbf{More close-ups.}
  Mesh normals in the regions boxed in the left column, on \scannetpp (rows 1--3) and \mipnerf (row 4).
  Our meshes stay flat on walls, ceilings, and furniture where GGGS and Gaussian Wrapping bulge, break into facets, or leave holes.}
  \label{fig:suppl-close}
\end{figure*}

As in \cref{fig:qualitative} of the main paper, we show the normals of the extracted meshes, rendered from a camera of the dataset.
\Cref{fig:suppl-far} shows the whole meshes of the six \tnt scenes from a wide view, background included.
\Cref{fig:suppl-close} adds close-ups on two other \scannetpp scenes and on the indoor \mipnerf scene Bonsai.
We pick the \scannetpp crops on textureless walls, where our normal error against the laser scan is lower than that of the baselines by the largest margin.
As \mipnerf has no ground-truth geometry, we pick its crop by eye.

%% file: figures/suppl_kappa.pdf_tex
\begingroup%
  \makeatletter%
  \providecommand\color[2][]{%
    \errmessage{(Inkscape) Color is used for the text in Inkscape, but the package 'color.sty' is not loaded}%
    \renewcommand\color[2][]{}%
  }%
  \providecommand\transparent[1]{%
    \errmessage{(Inkscape) Transparency is used (non-zero) for the text in Inkscape, but the package 'transparent.sty' is not loaded}%
    \renewcommand\transparent[1]{}%
  }%
  \providecommand\rotatebox[2]{#2}%
  \newcommand*\fsize{\dimexpr\f@size pt\relax}%
  \newcommand*\lineheight[1]{\fontsize{\fsize}{#1\fsize}\selectfont}%
  \ifx\svgwidth\undefined%
    \setlength{\unitlength}{495bp}%
    \ifx\svgscale\undefined%
      \relax%
    \else%
      \setlength{\unitlength}{\unitlength * \real{\svgscale}}%
    \fi%
  \else%
    \setlength{\unitlength}{\svgwidth}%
  \fi%
  \global\let\svgwidth\undefined%
  \global\let\svgscale\undefined%
  \makeatother%
  \begin{picture}(1,0.14981819)%
    \lineheight{1}%
    \setlength\tabcolsep{0pt}%
    \put(0,0){\includegraphics[width=\unitlength,page=1]{figures/suppl_kappa.pdf}}%
    \put(0.09672727,0.13821415){\makebox(0,0)[t]{\lineheight{1.25}\smash{\begin{tabular}[t]{c}Reference\end{tabular}}}}%
    \put(0.27078788,0.13821415){\color[rgb]{0.23137255,0.24705882,0.2745098}\makebox(0,0)[t]{\lineheight{1.25}\smash{\begin{tabular}[t]{c}(a) Wall\end{tabular}}}}%
    \put(0,0){\includegraphics[width=\unitlength,page=2]{figures/suppl_kappa.pdf}}%
    \put(0.39781818,0.13821415){\color[rgb]{0.22745098,0.43529412,0.69019608}\makebox(0,0)[t]{\lineheight{1.25}\smash{\begin{tabular}[t]{c}$\kappa_k$\end{tabular}}}}%
    \put(0.54060606,0.13821415){\color[rgb]{0.23137255,0.24705882,0.2745098}\makebox(0,0)[t]{\lineheight{1.25}\smash{\begin{tabular}[t]{c}(b) Carpet\end{tabular}}}}%
    \put(0,0){\includegraphics[width=\unitlength,page=3]{figures/suppl_kappa.pdf}}%
    \put(0.66739394,0.13821415){\color[rgb]{0.22745098,0.43529412,0.69019608}\makebox(0,0)[t]{\lineheight{1.25}\smash{\begin{tabular}[t]{c}$\kappa_k$\end{tabular}}}}%
    \put(0.81042424,0.13821415){\color[rgb]{0.23137255,0.24705882,0.2745098}\makebox(0,0)[t]{\lineheight{1.25}\smash{\begin{tabular}[t]{c}(c) Coat stand\end{tabular}}}}%
    \put(0,0){\includegraphics[width=\unitlength,page=4]{figures/suppl_kappa.pdf}}%
    \put(0.93745455,0.13821415){\color[rgb]{0.22745098,0.43529412,0.69019608}\makebox(0,0)[t]{\lineheight{1.25}\smash{\begin{tabular}[t]{c}$\kappa_k$\end{tabular}}}}%
    \put(0,0){\includegraphics[width=\unitlength,page=5]{figures/suppl_kappa.pdf}}%
    \put(0.05369116,0.09685597){\makebox(0,0)[t]{\lineheight{1.25}\smash{\begin{tabular}[t]{c}a\end{tabular}}}}%
    \put(0.13037361,0.01760316){\makebox(0,0)[t]{\lineheight{1.25}\smash{\begin{tabular}[t]{c}b\end{tabular}}}}%
    \put(0.08796264,0.05187464){\makebox(0,0)[t]{\lineheight{1.25}\smash{\begin{tabular}[t]{c}c\end{tabular}}}}%
    \put(0.41127273,0.01230304){\makebox(0,0)[t]{\lineheight{1.25}\smash{\begin{tabular}[t]{c}keeps 91\%\end{tabular}}}}%
    \put(0.68109094,0.01230304){\makebox(0,0)[t]{\lineheight{1.25}\smash{\begin{tabular}[t]{c}keeps 70\%\end{tabular}}}}%
    \put(0.95090912,0.01230304){\makebox(0,0)[t]{\lineheight{1.25}\smash{\begin{tabular}[t]{c}keeps 23\%\end{tabular}}}}%
  \end{picture}%
\endgroup%

%% file: figures/geosvr.pdf_tex
\begingroup%
  \makeatletter%
  \providecommand\color[2][]{%
    \errmessage{(Inkscape) Color is used for the text in Inkscape, but the package 'color.sty' is not loaded}%
    \renewcommand\color[2][]{}%
  }%
  \providecommand\transparent[1]{%
    \errmessage{(Inkscape) Transparency is used (non-zero) for the text in Inkscape, but the package 'transparent.sty' is not loaded}%
    \renewcommand\transparent[1]{}%
  }%
  \providecommand\rotatebox[2]{#2}%
  \newcommand*\fsize{\dimexpr\f@size pt\relax}%
  \newcommand*\lineheight[1]{\fontsize{\fsize}{#1\fsize}\selectfont}%
  \ifx\svgwidth\undefined%
    \setlength{\unitlength}{495bp}%
    \ifx\svgscale\undefined%
      \relax%
    \else%
      \setlength{\unitlength}{\unitlength * \real{\svgscale}}%
    \fi%
  \else%
    \setlength{\unitlength}{\svgwidth}%
  \fi%
  \global\let\svgwidth\undefined%
  \global\let\svgscale\undefined%
  \makeatother%
  \begin{picture}(1,0.52763635)%
    \lineheight{1}%
    \setlength\tabcolsep{0pt}%
    \put(0,0){\includegraphics[width=\unitlength,page=1]{figures/geosvr.pdf}}%
    \put(0.12281818,0.51239594){\makebox(0,0)[t]{\lineheight{1.25}\smash{\begin{tabular}[t]{c}Image\end{tabular}}}}%
    \put(0.37427273,0.51239594){\makebox(0,0)[t]{\lineheight{1.25}\smash{\begin{tabular}[t]{c}Ours\end{tabular}}}}%
    \put(0.62572724,0.51239594){\makebox(0,0)[t]{\lineheight{1.25}\smash{\begin{tabular}[t]{c}GeoSVR\end{tabular}}}}%
    \put(0.87718179,0.51239594){\makebox(0,0)[t]{\lineheight{1.25}\smash{\begin{tabular}[t]{c}GeoSVR + our loss\end{tabular}}}}%
  \end{picture}%
\endgroup%

%% file: figures/suppl_far.pdf_tex
\begingroup%
  \makeatletter%
  \providecommand\color[2][]{%
    \errmessage{(Inkscape) Color is used for the text in Inkscape, but the package 'color.sty' is not loaded}%
    \renewcommand\color[2][]{}%
  }%
  \providecommand\transparent[1]{%
    \errmessage{(Inkscape) Transparency is used (non-zero) for the text in Inkscape, but the package 'transparent.sty' is not loaded}%
    \renewcommand\transparent[1]{}%
  }%
  \providecommand\rotatebox[2]{#2}%
  \newcommand*\fsize{\dimexpr\f@size pt\relax}%
  \newcommand*\lineheight[1]{\fontsize{\fsize}{#1\fsize}\selectfont}%
  \ifx\svgwidth\undefined%
    \setlength{\unitlength}{495bp}%
    \ifx\svgscale\undefined%
      \relax%
    \else%
      \setlength{\unitlength}{\unitlength * \real{\svgscale}}%
    \fi%
  \else%
    \setlength{\unitlength}{\svgwidth}%
  \fi%
  \global\let\svgwidth\undefined%
  \global\let\svgscale\undefined%
  \makeatother%
  \begin{picture}(1,0.84738702)%
    \lineheight{1}%
    \setlength\tabcolsep{0pt}%
    \put(0,0){\includegraphics[width=\unitlength,page=1]{figures/suppl_far.pdf}}%
    \put(0.14527273,0.831985){\makebox(0,0)[t]{\lineheight{1.25}\smash{\begin{tabular}[t]{c}Image\end{tabular}}}}%
    \put(0.02041212,0.74107446){\rotatebox{90}{\makebox(0,0)[lt]{\lineheight{1.25}\smash{\begin{tabular}[t]{l}Barn\end{tabular}}}}}%
    \put(0.02041212,0.58434456){\rotatebox{90}{\makebox(0,0)[lt]{\lineheight{1.25}\smash{\begin{tabular}[t]{l}Caterpillar\end{tabular}}}}}%
    \put(0.02041212,0.44359697){\rotatebox{90}{\makebox(0,0)[lt]{\lineheight{1.25}\smash{\begin{tabular}[t]{l}Courthouse\end{tabular}}}}}%
    \put(0.02041212,0.31706656){\rotatebox{90}{\makebox(0,0)[lt]{\lineheight{1.25}\smash{\begin{tabular}[t]{l}Ignatius\end{tabular}}}}}%
    \put(0.02041212,0.16134549){\rotatebox{90}{\makebox(0,0)[lt]{\lineheight{1.25}\smash{\begin{tabular}[t]{l}Meetingroom\end{tabular}}}}}%
    \put(0.02041212,0.04822796){\rotatebox{90}{\makebox(0,0)[lt]{\lineheight{1.25}\smash{\begin{tabular}[t]{l}Truck\end{tabular}}}}}%
    \put(0.39000001,0.831985){\makebox(0,0)[t]{\lineheight{1.25}\smash{\begin{tabular}[t]{c}GGGS\end{tabular}}}}%
    \put(0.63472728,0.831985){\makebox(0,0)[t]{\lineheight{1.25}\smash{\begin{tabular}[t]{c}G. Wrapping\end{tabular}}}}%
    \put(0.87945452,0.831985){\makebox(0,0)[t]{\lineheight{1.25}\smash{\begin{tabular}[t]{c}Ours\end{tabular}}}}%
  \end{picture}%
\endgroup%

%% file: figures/suppl_close.pdf_tex
\begingroup%
  \makeatletter%
  \providecommand\color[2][]{%
    \errmessage{(Inkscape) Color is used for the text in Inkscape, but the package 'color.sty' is not loaded}%
    \renewcommand\color[2][]{}%
  }%
  \providecommand\transparent[1]{%
    \errmessage{(Inkscape) Transparency is used (non-zero) for the text in Inkscape, but the package 'transparent.sty' is not loaded}%
    \renewcommand\transparent[1]{}%
  }%
  \providecommand\rotatebox[2]{#2}%
  \newcommand*\fsize{\dimexpr\f@size pt\relax}%
  \newcommand*\lineheight[1]{\fontsize{\fsize}{#1\fsize}\selectfont}%
  \ifx\svgwidth\undefined%
    \setlength{\unitlength}{495bp}%
    \ifx\svgscale\undefined%
      \relax%
    \else%
      \setlength{\unitlength}{\unitlength * \real{\svgscale}}%
    \fi%
  \else%
    \setlength{\unitlength}{\svgwidth}%
  \fi%
  \global\let\svgwidth\undefined%
  \global\let\svgscale\undefined%
  \makeatother%
  \begin{picture}(1,0.67709092)%
    \lineheight{1}%
    \setlength\tabcolsep{0pt}%
    \put(0,0){\includegraphics[width=\unitlength,page=1]{figures/suppl_close.pdf}}%
    \put(0.14527273,0.6616889){\makebox(0,0)[t]{\lineheight{1.25}\smash{\begin{tabular}[t]{c}Image\end{tabular}}}}%
    \put(0.02045227,0.53603915){\rotatebox{90}{\makebox(0,0)[lt]{\lineheight{1.25}\smash{\begin{tabular}[t]{l}5a269ba6fe\end{tabular}}}}}%
    \put(0.02042071,0.37183839){\rotatebox{90}{\makebox(0,0)[lt]{\lineheight{1.25}\smash{\begin{tabular}[t]{l}dc263dfbf0\end{tabular}}}}}%
    \put(0.02042071,0.20747475){\rotatebox{90}{\makebox(0,0)[lt]{\lineheight{1.25}\smash{\begin{tabular}[t]{l}dc263dfbf0\end{tabular}}}}}%
    \put(0.02041212,0.05799496){\rotatebox{90}{\makebox(0,0)[lt]{\lineheight{1.25}\smash{\begin{tabular}[t]{l}Bonsai\end{tabular}}}}}%
    \put(0.39000001,0.6616889){\makebox(0,0)[t]{\lineheight{1.25}\smash{\begin{tabular}[t]{c}GGGS\end{tabular}}}}%
    \put(0.63472728,0.6616889){\makebox(0,0)[t]{\lineheight{1.25}\smash{\begin{tabular}[t]{c}G. Wrapping\end{tabular}}}}%
    \put(0.87945452,0.6616889){\makebox(0,0)[t]{\lineheight{1.25}\smash{\begin{tabular}[t]{c}Ours\end{tabular}}}}%
  \end{picture}%
\endgroup%